\documentclass[letterpaper]{article} 
\usepackage{aaai2027}  
\usepackage[hyphens]{url}  
\usepackage{graphicx} 
\usepackage{natbib}  
\usepackage{caption} 
\usepackage{multicol}
\usepackage{multirow}
\usepackage{aliascnt}
\usepackage{diagbox}
\usepackage{amsmath}
\usepackage{times}
\usepackage{makecell}
\usepackage{bm}
\usepackage{xcolor}
\definecolor{mydarkblue}{rgb}{0,0.08,0.45}

\usepackage[colorlinks=true,
    linkcolor=mydarkblue,
    citecolor=mydarkblue,
    filecolor=mydarkblue,
    urlcolor=mydarkblue
]{hyperref}
\usepackage{subcaption}
\usepackage{enumitem}
\usepackage{float}
\usepackage{amssymb}
\usepackage{svg}
\usepackage{tabularx}
\usepackage{placeins}
\usepackage{pifont}
\usepackage{tabularray}
\usepackage{array}
\usepackage{algorithm}
\usepackage{algorithmic}

\usepackage{newfloat}
\usepackage{listings}
\DeclareCaptionStyle{ruled}{labelfont=normalfont,labelsep=colon,strut=off} 
\floatstyle{ruled}
\newfloat{listing}{tb}{lst}{}
\floatname{listing}{Listing}

\usepackage{booktabs}

\title{PRISM: Towards Efficient and Powerful Multivariate Time Series Modeling \\ via Frequency-Aware Partial Mixing}
\author{
    Yining Wang\textsuperscript{\rm 1}, Fujun Han\textsuperscript{\rm 2}, Ke Li\textsuperscript{\rm 3},
    Shicheng Dai\textsuperscript{\rm 2}, Longfei Yu\textsuperscript{\rm 1}, Zhaohui Peng\textsuperscript{\rm 1}\corresponding
}
\affiliations{
    \textsuperscript{\rm 1}School of Computer Science and Technology, Shandong University, Qingdao, China\\
    wangyning@mail.sdu.edu.cn, \{yulongfei,pzh\}@sdu.edu.cn \\
    \textsuperscript{\rm 2}School of Data Science, The Chinese University of Hong Kong, Shenzhen, Shenzhen, China\\
    hanfujun@cuhk.edu.cn, shichengdai@link.cuhk.edu.cn\\
    \textsuperscript{\rm 3}School of Electronic Information and Communications, \\ Huazhong University of Science and Technology, Wuhan, China \\
    like@hust.edu.cn

}

\begin{document}

\maketitle

\begin{abstract}

Multivariate Time Series (MTS) analysis is fundamental to a wide range of applications,
\textit{e.g.}, human health monitoring and industrial time series forecasting.
Most existing methods mainly focus on Transformer- and GNN-based architectures,
yet they still ignore two key limitations, \textit{i.e.}, high computational costs and limited adaptability across diverse tasks.
To address these issues, we propose \textbf{PRISM}, a partial-mixing and frequency-aware spectral modeling framework for MTS analysis.
Specifically, PRISM incorporates a Bottleneck Adaptive Spectral Block (BASB) that leverages Fourier analysis to selectively
refine low-frequency components while processing high-frequency components in a lightweight manner,
enabling effective modeling of both long-range and short-range temporal dependencies with improved efficiency.
Then, an Asymmetric Partial-Mixing Block (APMB) is introduced to capture local patterns and facilitate cross-channel information fusion through depthwise
separable convolutions and channel shuffle operations with minimal computational overhead.
Finally, comprehensive experiments on classification and forecasting benchmarks demonstrate that PRISM consistently outperforms competitive works,
\textit{e.g.}, achieving gains of 1.80\% on ISRUC-S3 and 1.25\% on UCI-HAR.
At the same time, PRISM maintains low computational complexity, requiring substantially fewer FLOPs and enabling faster inference.

\end{abstract}

\begin{links}
    \link{Code}{https://github.com/wyn404/PRISM}
\end{links}

\section{Introduction}

Multivariate Time Series (MTS) analysis has been widely applied in numerous real-world scenarios,
such as human health monitoring~\cite{anguita2013public,khalighi2016isruc} and industrial time series forecasting~\cite{saxena2008damage}.
However, MTS data often exhibit long-range temporal dependencies and complex inter-sensor correlations,
making effective representation learning particularly challenging.
Existing methods are largely dominated by Transformer-based and GNN-based architectures.
Transformer-based models~\cite{vaswani2017attention,li2025hstnet,han2024ada,liu2024itransformer,cui2025wavelet,cui2026position} have demonstrated strong capability in
modeling long-range temporal dependencies through self-attention mechanisms,
while GNN-based methods~\cite{kipf2017semi,wang2024fully} are effective at capturing structural relationships among sensors.
Nevertheless, the quadratic complexity of self-attention often incurs substantial computational overhead,
limiting the efficiency and scalability of Transformer-based approaches~\cite{wen2023transformers}.
Meanwhile, repeated graph aggregation operations in GNNs may introduce redundant feature
propagation and increase computational costs~\cite{wang2022gnn}.

\begin{figure}[t]
    \centering
    \begin{subfigure}{0.49\linewidth}
        \centering
        \includegraphics[width=\linewidth]{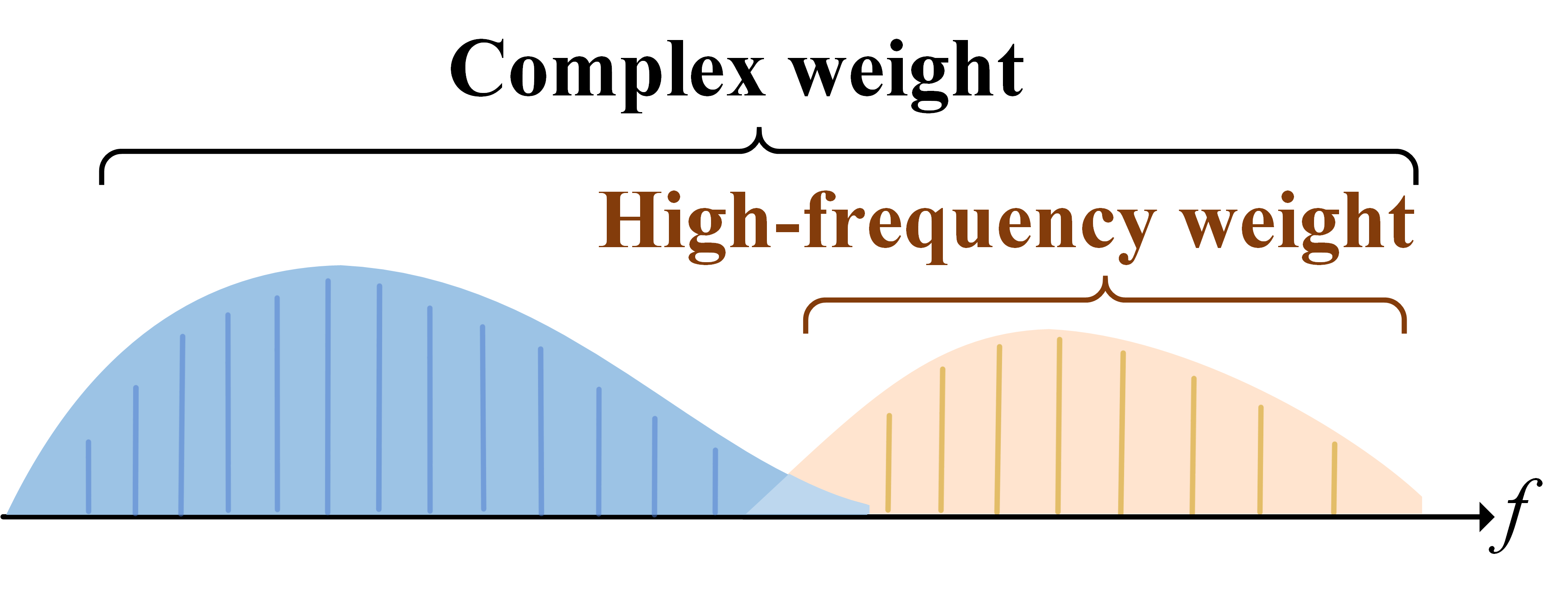}
        \caption{Previous, ASB}
        \label{fig:fig1_one_one}
    \end{subfigure}
    \hfill
    \begin{subfigure}{0.49\linewidth}
        \centering
        \includegraphics[width=\linewidth]{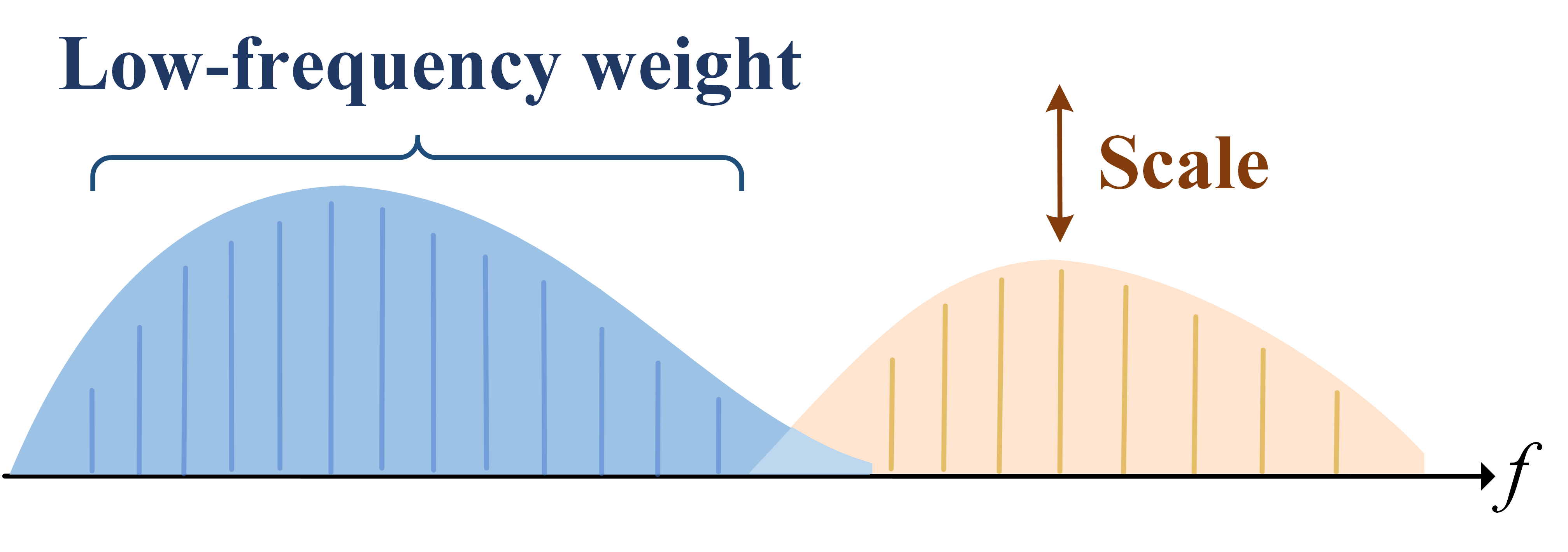}
        \caption{Ours, BASB}
        \label{fig:fig1_one_two}
    \end{subfigure}
    \par\vspace{8pt}
    \begin{subfigure}{0.49\linewidth}
        \centering
        \includegraphics[width=\linewidth]{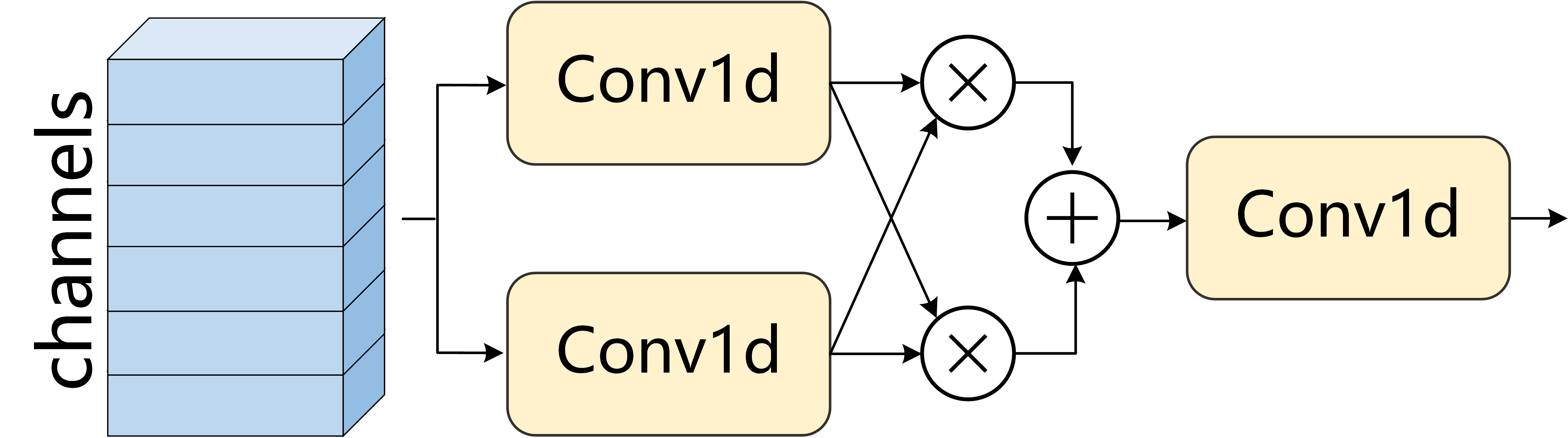}
        \caption{Previous, ICB}
        \label{fig:fig1_two_one}
    \end{subfigure}
    \hfill
    \begin{subfigure}{0.49\linewidth}
        \centering
        \includegraphics[width=\linewidth]{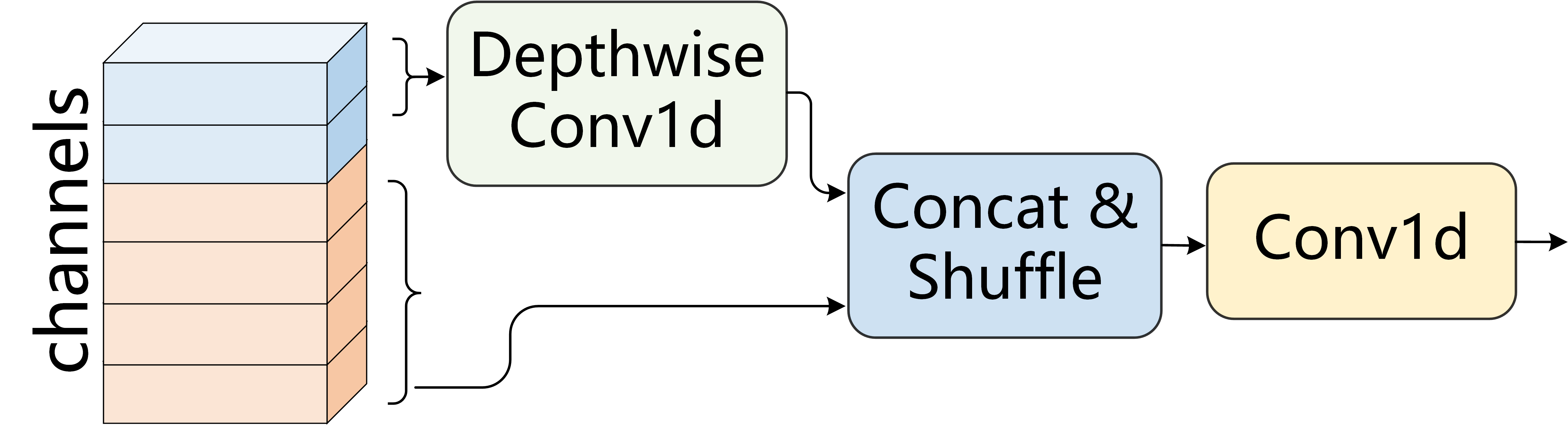}
        \caption{Ours, APMB}
        \label{fig:fig1_two_two}
    \end{subfigure}
    \caption{
    The computational reduction strategies. In (a) (ASB),
    learnable complex-valued weights are applied to both full- and high-frequency regions,
    while (c) (ICB) applies convolution across all channels,
    both introducing extra computational costs. In contrast, (b) uses learnable
    complex-valued weights only in the low-frequency region and simple scaling in the high-frequency region,
    while (d) applies depthwise separable convolution to only a subset of channels, reducing computational overhead.
    \textit{f} denotes frequency.
    }
    \label{fig:fig1}
\end{figure}

Consequently, some researchers have explored frequency-domain modeling and convolution operations
as efficient alternatives to Transformer- and GNN-based architectures for time series analysis.
Frequency-domain approaches are capable of capturing global temporal characteristics and long-range dependencies in the spectral space,
and have achieved promising performance in MTS analysis~\cite{eldele2024tslanet,wu2025catch}.
CATCH~\cite{wu2025catch} improves MTS anomaly detection performance by capturing fine-grained
spectral characteristics and channel correlations in the frequency domain.
Meanwhile, convolution operations~\cite{wang2025class,li2026ada,li2026s,han2026ovid,han2024mf}
have shown strong capability in capturing local temporal patterns~\cite{eldele2024tslanet}.
Notably, even a simple three-layer CNN, which has been widely adopted for feature extraction~\cite{eldele2021time,wang2024fully},
can achieve competitive performance on both classification and forecasting tasks relative
to several state-of-the-art Transformer-based~\cite{wu2023timesnet} and GNN-based models.
TSLANet~\cite{eldele2024tslanet} integrates adaptive spectral filtering with interactive convolutional operations to
jointly model global and local temporal dependencies, demonstrating strong effectiveness in MTS analysis.

Although these methods have achieved promising results, they still suffer from several limitations.
First, they often perform complex-valued filtering over broad or even entire frequency regions,
resulting in redundant spectral computation. As shown in Fig.~\ref{fig:fig1_one_one},
the Adaptive Spectral Block (ASB)~\cite{eldele2024tslanet} extracts global spectral features across the full frequency
domain using learnable complex-valued weights and further introduces an additional learnable complex filter in the
high-frequency region to capture fine-grained spectral information.
Another limitation lies in existing convolutional designs.
As shown in Fig.~\ref{fig:fig1_two_one}, the Interactive Convolution Block (ICB)~\cite{eldele2024tslanet}
adopts multi-branch and stacked structures, where convolution is typically applied uniformly across all channels.
While effective for local pattern extraction, such designs may incur redundant computations and parameter overhead.

To this end, we introduce PRISM, a framework for partial-mixing and frequency-aware spectral modeling for MTS analysis,
which follows the multi-block architecture design of Transformers, thereby enabling scalable feature modeling.
Specifically, we propose a Bottleneck Adaptive Spectral Block (BASB), which performs fine-grained filtering on low-frequency components
using learnable complex-valued filters while applying global scaling to high-frequency regions.
This design reduces redundant spectral computation and alleviates unstable perturbations from noisy high-frequency components.
Furthermore, we introduce an Asymmetric Partial-Mixing Block (APMB), where only a subset of channels is processed by depthwise separable convolution
while the remaining channels are preserved through an identity path.
Channel shuffle and pointwise projection are further employed to promote information exchange between evolved and untouched features,
enabling efficient feature integration with low computational complexity.
Finally, we conduct extensive experiments on mainstream classification and forecasting benchmarks,
demonstrating that the proposed method not only achieves superior performance but also significantly reduces computational cost.
In summary, the contributions of this paper can be summarized as follows:
\begin{itemize}
    \item We propose a partial mixing and frequency-aware spectral modeling framework for efficient and powerful MTS analysis, namely PRISM, which leverages frequency-domain modeling and convolution operations to learn both long- and short-term relationships within MTS data.
    \item We design two effective modules, a bottleneck adaptive spectral block, which reduces spectral computation by performing fine-grained filtering on low-frequency components while applying lightweight scaling to high-frequency regions, and an asymmetric partial-mixing block, which reduces computational cost by performing convolution on partial channels while promoting cross-channel feature interaction.
    \item Comprehensive experiments on MTS classification and forecasting benchmarks demonstrate that PRISM achieves competitive performance against state-of-the-art methods (\textit{e.g.}, with gains of 1.80\% on ISRUC-S3 and 1.25\% on UCI-HAR) with substantially fewer FLOPs and faster inference.
\end{itemize}

\section{Related Works}

\subsubsection{Transformer-based Models}

Since the introduction of Transformer~\cite{vaswani2017attention}, it has been widely applied in time series analysis.
For example, \cite{wu2021autoformer,zhou2021informer,zhang2023crossformer} have demonstrated
the strong capability of Transformers in modeling intrinsic dependencies within time series data and successfully applied them to forecasting tasks.
Nevertheless, the effectiveness of Transformers in time series tasks remains controversial.
For instance, the permutation-invariance property in Transformers may lead to the
loss of temporal information in time series~\cite{zeng2023transformers}.
In addition, ~\cite{eldele2024tslanet} pointed out that Transformers usually involve a large number of parameters
and high computational complexity, thereby requiring substantial computational resources.
Moreover, when trained on relatively small datasets, they are also prone to overfitting~\cite{wen2023transformers}.

\subsubsection{GNN-based Models}

Since GNNs can effectively capture correlations among sensors, they have been widely adopted for MTS analysis.
Existing studies~\cite{wang2024fully,wang2025class,hu2025timefilter} have demonstrated the strong capability of GNNs in modeling inter-sensor
relationships and extracting spatial features from MTS data.
Despite their effectiveness, these methods still suffer from several limitations. Repeated graph aggregation operations
may result in redundant feature propagation, increasing computational complexity while weakening the discriminative capability
of learned representations~\cite{jin2022multivariate,yi2023fouriergnn}.
Furthermore, the graph structures adopted by existing GNN-based methods are often fixed or only weakly adaptive,
making it difficult to capture dynamically evolving inter-sensor dependencies in real-world MTS data~\cite{corradini2025systematic}.
Consequently, their effectiveness may be limited when modeling complex temporal dynamics and evolving sensor relationships.

\subsubsection{Convolution-based Models}

CNNs have demonstrated strong effectiveness in time series tasks, especially in classification tasks,
due to their capability in extracting local features~\cite{eldele2021time,yue2022ts2vec}.
However, their limited ability to capture long-range dependencies often leads to challenges in forecasting tasks.
To address this issue, some studies attempted to combine CNNs with Transformers to leverage the advantages of
both architectures~\cite{thomas2023cnn,zhang2025coupled}.
A notable attempt is TSLANet~\cite{eldele2024tslanet}, which proposes a general convolution-based architecture
that captures long-range dependencies by extracting adaptive spectral features.
This method not only fully exploits the powerful local feature learning capability of CNNs,
but also effectively captures global temporal patterns, providing a new perspective for MTS analysis.

\begin{figure*}[htbp]
    \centering
    \includegraphics[width=0.99\linewidth]{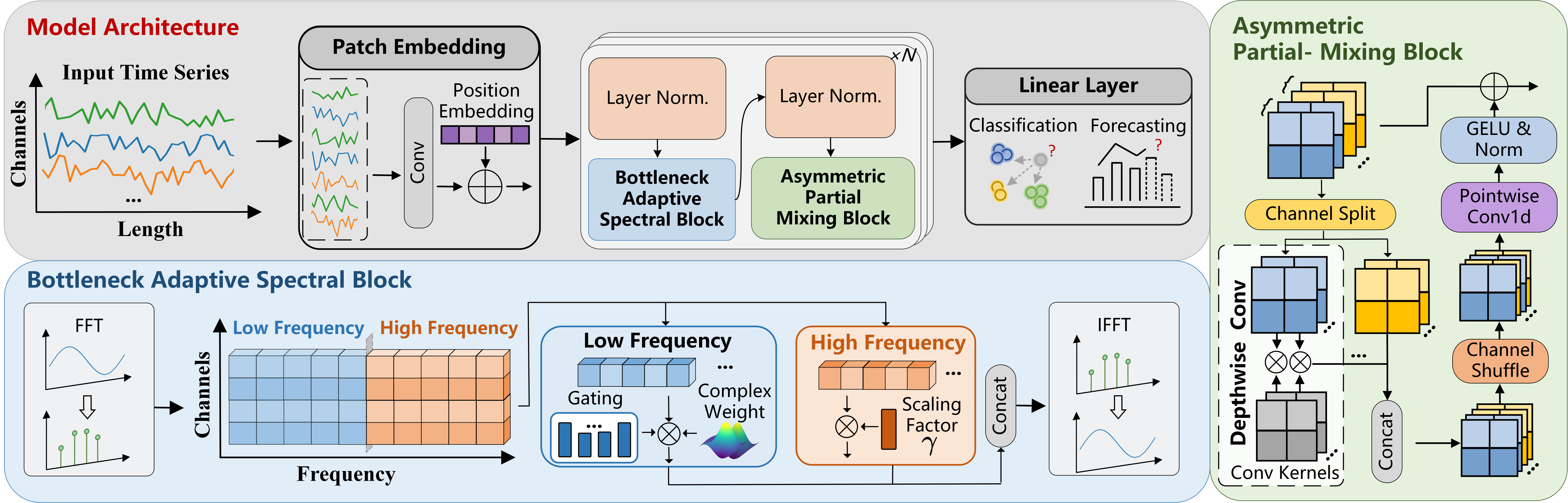}
    \caption{
    The overall architecture of the proposed PRISM.
    The input time series is first split into patches and positional embeddings are added.
    The embeddings then pass through stacked PRISM layers, each containing a Bottleneck Adaptive Spectral Block (BASB)
    that refines low-frequency components with learnable complex filters while scaling high-frequency regions to
    capture long-term dependencies, and an Asymmetric Partial-Mixing Block (APMB) that applies depthwise separable convolutions to part of the channels,
    followed by channel shuffle and pointwise convolution for feature fusion.
    Finally, a linear layer produces outputs for downstream tasks.
    }
    \label{fig:model}
\end{figure*}

\section{Methodology}

\subsection{Preliminaries}

\subsubsection{Problem Formulation}

Given a dataset $\mathcal{D}=\{X_k,y_k\}_{k=1}^{n}$ consisting of $n$ labeled samples,
where each sample is represented as a MTS $X_k\in\mathbb{R}^{N\times T}$, with $N$ variables observed over $T$ timestamps,
the objective is to learn an encoder $\mathcal{F}(\cdot)$ that captures long-range temporal dependencies
and inter-variable correlations to obtain representations $H=\mathcal{F}(X)$ for downstream tasks.

\subsubsection{Discrete Fourier Transform}

We briefly review the Discrete Fourier Transform (DFT), which serves as the foundation of our spectral modeling.
Given a discrete sequence $x[n]$ of length $T$, the DFT transforms the sequence from the time domain into its frequency-domain representation:
\begin{equation}
    F[m] = \sum_{n=0}^{T-1} x[n] e^{-j(2\pi / T) mn}, ~ 0 \le m \le T-1
\end{equation}
where $j=\sqrt{-1}$ denotes the imaginary unit.
Each coefficient $F[m]$ represents the spectral response of the signal at the $m$-th frequency and encodes its corresponding amplitude and phase information.
Since the DFT is an invertible transformation, the original sequence can be reconstructed from its spectral coefficients through the Inverse Discrete Fourier Transform (IDFT):
\begin{equation}
    x[n] = \frac{1}{T} \sum_{m=0}^{T-1} F[m] e^{j(2\pi / T) mn}
\end{equation}

For real-valued time series, the spectrum exhibits the Hermitian symmetry property, $ F[T-m] = F^{*}[m],$
where $(\cdot)^*$ denotes the complex conjugate operator. Consequently,
only the unique frequency components within the range $0 \le m \le \lfloor T/2 \rfloor$ are
sufficient to fully characterize the spectral properties of the signal.
In practice, the Fast Fourier Transform (FFT) and its inverse counterpart (IFFT) are commonly employed to efficiently
compute the DFT and IDFT.

\subsection{Overall Architecture}

Fig.~\ref{fig:model} shows the overall architecture of our proposed model, it integrates two novel components,
\textit{i.e.}, the Bottleneck Adaptive Spectral Block (BASB) and the Asymmetric Partial-Mixing Block (APMB).
The two components form a single layer that could be extended to multiple layers.
The BASB employs the FFT to project the input time series into the frequency domain,
where the spectrum is partitioned into low-frequency and high-frequency regions.
It performs fine-grained filtering on informative low-frequency components using learnable complex-valued filters,
while applying lightweight global scaling to high-frequency regions.
The processed frequency representations are then transformed back to the time domain via the IFFT.
The APMB adopts a channel partition strategy, applying depthwise separable convolutions to only a subset of channels
to efficiently capture complex temporal patterns. Subsequently, channel shuffle and pointwise convolution operations
are employed to facilitate information exchange and feature fusion between evolved and untouched channels.
Together, BASB and APMB form a unified framework that effectively captures both global temporal dependencies
and local temporal patterns while maintaining computational efficiency.

\subsection{Embedding Layer}

Given an input time series $\bm{X}$, with each signal $X \in \mathbb{R}^{N \times T}$,
where $N$ denotes the number of channels and $T$ denotes the temporal length.
First, the signal $X$ is divided into a set of $L$ patches $\{P_1, P_2, ..., P_L\}$,
where each patch $P_i$ captures a segment of $X$. The dimension of each patch is
determined by the predefined patch size $p$, such that each patch $P_i \in \mathbb{R}^{N \times p}$.

Each patch is then mapped into another dimension $p'$, \textit{i.e.}, $P_i \xrightarrow{\text{Conv1D}} P'_i \in \mathbb{R}^{C \times p'}$.
Next, the positional embeddings are added to each patch to retain the temporal ordering disrupted during the segmentation process.
The positional embedding for the $i$-th patch is denoted as $E_i$, a vector that aligns dimensionally with the patch.
The augmented patch results from adding both inputs, \textit{i.e.}, $X_{PE_i} = P'_i + E_i$,
and $X_{PE} = \{X_{PE_1}, X_{PE_2},...,X_{PE_L}\}$.
Notably, the positional embeddings are learnable parameters, allowing the model to capture temporal relationships within the time series.

\subsection{Bottleneck Adaptive Spectral Block}

Although frequency-domain modeling has demonstrated strong capability in capturing
temporal dependencies, existing spectral blocks often apply learnable complex transformations
broadly across frequency components,
which may introduce unnecessary computational overhead and increase the risk of fitting high-frequency noise~\cite{eldele2024tslanet,wang2026damr}.
In practice, dominant signals in MTS are often concentrated in low-frequency regions,
whereas high-frequency components may correspond to noise or minor fluctuations.

To address this limitation, we propose a Bottleneck Adaptive Spectral Block (BASB),
which adopts a frequency-aware bottleneck design.
Specifically, BASB allocates fine-grained modeling capacity to low-frequency components
while applying lightweight operations to high-frequency regions,
thereby improving computational efficiency without compromising representation quality.

\subsubsection{Fast Fourier Transform}

Given a discrete time series $x[n]$, we obtain its frequency-domain representation $X[k]$ by applying the FFT along the temporal dimension.
Similarly, for the input features $X_{PE} \in \mathbb{R}^{C \times L}$, where $C$ and $L$
denote the feature dimension and sequence length, respectively, we first
transform the input into the frequency domain via the one-dimensional FFT along the
temporal dimension:
\begin{equation}
    H = \mathcal{F}_{\theta}[X_{PE}] \in \mathbb{C}^{C \times L'}
    \label{FFT}
\end{equation}
where $\mathcal{F}_{\theta}[\cdot]$ denotes the one-dimensional real-valued FFT operation along the temporal dimension,
and $L'=\lfloor L/2 \rfloor+1$ is the length of the frequency-domain representation.
The transformation is applied independently to each channel, capturing the spectral characteristics of the original time series.

\subsubsection{Adaptive Spectral Gating}

To distinguish dominant frequency components, we compute the magnitude spectrum
$M = |H|$ and normalize it using a standard deviation-based scaling strategy:
\begin{equation}
    \hat{M} = \frac{M}{\phi(M) + \epsilon}
\end{equation}
where $\phi(\cdot)$ denotes the standard deviation computed along the temporal
dimension and $\epsilon$ is a small constant for numerical stability.
Compared to median-based normalization, this formulation
provides a more computationally efficient approximation while preserving robustness.
We then introduce a threshold parameter $\theta$ to construct an adaptive
frequency mask:
\begin{equation}
    \tilde{M} = \mathbb{I} \big( \sigma(\hat{M} - \theta) > 0.5 \big)
\end{equation}
where $\sigma(\cdot)$ denotes the sigmoid function and $\mathbb{I}(\cdot)$ is the
indicator function. This gating mechanism selectively preserves frequency components
with significant spectral energy while suppressing less informative ones.

\subsubsection{Bottleneck Spectral Filtering}

Instead of processing all frequency components equally, BASB explicitly partitions
the spectrum into low-frequency and high-frequency regions. Let $K = \lfloor \alpha \cdot L' \rfloor$
denote the cutoff index, where $\alpha \in (0,1)$ controls the proportion of low-frequency
components.

Since low-frequency components typically encode the dominant trends and long-term dependencies in time series,
they carry the most informative structural patterns.
For the low-frequency components, we apply learnable complex-valued filters to capture fine-grained spectral patterns:

\begin{equation}
    H_{\text{low}} = H_{:K} \odot W_{\text{low}} \odot \tilde{M}_{:K}
\end{equation}
where $W_{\text{low}} \in \mathbb{C}^{C}$ denotes the learnable complex-valued low-frequency weights.

In contrast, high-frequency components often correspond to rapid fluctuations and noise,
contributing less to the underlying temporal structure.
For the high-frequency components, we employ a lightweight global scaling strategy:

\begin{equation}
    H_{\text{high}} = H_{K:} \odot \gamma
\end{equation}
where $\gamma \in \mathbb{R}^{C}$ is a learnable scaling factor. This design reflects the
assumption that high-frequency components often correspond to noise or minor fluctuations,
thus requiring only coarse adjustment.
The final frequency representation is obtained by concatenating both parts:
\begin{equation}
    H_{\text{con}} = \mathrm{Concat}(H_{\text{low}}, H_{\text{high}})
\end{equation}

\subsubsection{Inverse Fast Fourier Transform}

Finally, the frequency representation is transformed back into the time domain:
\begin{equation}
    H_{{basb}} = \mathcal{F}^{-1}_{\theta}[H_{\text{con}}] \in \mathbb{R}^{C \times L}
\end{equation}
The IFFT ensures that the enhanced features remain consistent with the original structure of the input time series.
Through the bottleneck design, BASB effectively reduces computational complexity
while preserving the ability to capture essential temporal dynamics.
By emphasizing low-frequency components and
simplifying high-frequency processing, the module is well-suited for MTS analysis.

\subsection{Asymmetric Partial-Mixing Block}

After enhancing feature representation with BASB, we introduce the Asymmetric Partial-Mixing Block (APMB),
which adopts a split-and-shuffle convolutional design for efficient feature integration.
APMB consists of a partial evolution path and a global mixing mechanism to balance efficiency and representation capacity.
Specifically, a depthwise separable convolution is applied to a subset of channels to capture local patterns~\cite{chollet2017xception},
while a channel shuffle operation promotes interaction between processed and untouched features.
This enforced cross-channel mixing facilitates the propagation of local information across the feature space,
thereby improving the modeling of complex temporal dependencies in MTS.

Given the output of the IFFT operation $H_{{basb}}$, we first apply layer normalization to
stabilize feature distributions and then feed the normalized features into the APMB,
where the input channels are partitioned into two disjoint subsets along the channel dimension $C$:
\begin{equation}
    {H}_{p} = H_{basb}[1:C_s],~~{H}_{u} = H_{basb}[C_s: C]
\end{equation}
where $C_s = [r \cdot C]$ denotes the number of the channels selected for partial evolution,
and $r \in (0, 1)$ is the split ratio.
We apply a depthwise separable convolution to the subset $H_p$
to capture local temporal patterns while maintaining low computational overhead:
\begin{equation}
    \tilde{H}_p = \mathrm{DWConv}(H_p)
\end{equation}
where $\mathrm{DWConv}(\cdot)$ denotes a depthwise 1D convolution. The processed and untouched features are
concatenated and shuffled to break the channel isolation:
\begin{equation}
    H_m = \mathrm{Shuffle}(\mathrm{Concat}(\tilde{H}_p, H_u))
\end{equation}
where $\mathrm{Shuffle}(\cdot)$ performs channel permutation to enable cross-channel interaction
between the evolved and identity features.
We further apply a pointwise convolution for global feature integration:
\begin{equation}
    H_f = \psi(\mathrm{PWConv}(H_m))
\end{equation}
where $\mathrm{PWConv}(\cdot)$ is a $1 \times 1$ convolution and $\psi(\cdot)$ denotes
the $\text{GELU}$ activation function.
Finally, the output is generated by applying layer normalization and a residual connection:
\begin{equation}
    H_{{apmb}} = H_{basb} + \mathrm{Dropout}(\mathrm{Norm}(H_f))
\end{equation}

Finally, the output ${H}_{{apmb}}$ serves as the enhanced feature representation
and is fed into a task-specific linear layer for final prediction.

\begin{table*}[htbp]
\centering
    \resizebox{\textwidth}{!}{%
    \begin{tabular}{c|ccccccccccc}
    \toprule
    \makecell[c]{Models}
    & \multicolumn{1}{c}{\makecell[c]{PRISM\\\emph{(Ours)}}}
    & \multicolumn{1}{c}{\makecell[c]{APTF\\\small{(\hyperlink{cite.zhang2026amortized}{WWW'26})}}}
    & \multicolumn{1}{c}{\makecell[c]{CA-STGCL\\\small{(\hyperlink{cite.wang2025class}{ICDM'25})}}}
    & \multicolumn{1}{c}{\makecell[c]{TSLANet\\\small{(\hyperlink{cite.eldele2024tslanet}{ICML'24})}}}
    & \multicolumn{1}{c}{\makecell[c]{FC-STGNN\\\small{(\hyperlink{cite.wang2024fully}{AAAI'24})}}}
    & \multicolumn{1}{c}{\makecell[c]{iTransformer\\\small{(\hyperlink{cite.liu2024itransformer}{ICLR'24})}}}
    & \multicolumn{1}{c}{\makecell[c]{TimesNet\\\small{(\hyperlink{cite.wu2023timesnet}{ICLR'23})}}}
    & \multicolumn{1}{c}{\makecell[c]{GPT4TS\\\small{(\hyperlink{cite.zhou2023one}{NIPS'23})}}}
    & \multicolumn{1}{c}{\makecell[c]{Crossformer\\\small{(\hyperlink{cite.zhang2023crossformer}{ICLR'23})}}}
    & \multicolumn{1}{c}{\makecell[c]{PatchTST\\\small{(\hyperlink{cite.nie2023time}{ICLR'23})}}}
    & \multicolumn{1}{c}{\makecell[c]{TS2Vec\\\small{(\hyperlink{cite.yue2022ts2vec}{AAAI'22})}}} \\
    \midrule
    UCI-HAR
    & \textbf{\textcolor{red!80!black}{97.96}}
    & 89.07
    & \underline{\textcolor{blue!80!black}{96.71}}
    & 95.24
    & 95.71
    & 82.19
    & 88.12
    & 96.10
    & 89.41
    & 86.42
    & 92.67   \\
    ISRUC-S3
    & \textbf{\textcolor{red!80!black}{84.23}}
    & 53.17
    & 82.41
    & \underline{\textcolor{blue!80!black}{82.43}}
    & 80.72
    & 40.14
    & 72.54
    & 72.19
    & 71.72
    & 72.95
    & 41.07   \\
    Sleep-EDF
    & \textbf{\textcolor{red!80!black}{85.21}}
    & \underline{\textcolor{blue!80!black}{84.62}}
    & 83.92
    & 84.42
    & 81.04
    & 43.22
    & 74.62
    & 78.66
    & 83.10
    & 82.31
    & 48.28  \\
    UCR Archive
    & \textbf{\textcolor{red!80!black}{80.22}}
    & \underline{\textcolor{blue!80!black}{78.46}}
    & 72.43
    & 76.77
    & 69.86
    & 69.34
    & 63.75
    & 65.77
    & 70.31
    & 72.49
    & 71.02 \\
    UEA Archive
    & \textbf{\textcolor{red!80!black}{70.94}}
    & 63.57
    & 67.01
    & \underline{\textcolor{blue!80!black}{70.26}}
    & 63.87
    & 61.13
    & 56.42
    & 63.27
    & 64.64
    & 65.41
    & 58.18   \\
    \bottomrule
    \end{tabular}%
    }
\caption{Classification results across different dataset groups. Results denote the average accuracy (\%) over the corresponding datasets. The best results are in \textbf{\textcolor{red!80!black}{red}}, and the second-best results are \underline{\textcolor{blue!80!black}{blue}}. Full results can be found in Table~\ref{tab:UCR_result} and \ref{tab:UEA_result}.}
\label{tab:class_result}
\end{table*}

\begin{table*}[htbp]
\centering
\setlength{\tabcolsep}{2.5pt}
\resizebox{\textwidth}{!}{%
    \begin{tabular}{c|cc|cc|cc|cc|cc|cc|cc|cc|cc|cc}
    \toprule
    \makecell[c]{Models}
    & \multicolumn{2}{c|}{\makecell[c]{PRISM\\\emph{(Ours)}}}
    & \multicolumn{2}{c|}{\makecell[c]{TimeFilter\\\small{(\hyperlink{cite.hu2025timefilter}{ICML'25})}}}
    & \multicolumn{2}{c|}{\makecell[c]{CA-STGCL\\\small{(\hyperlink{cite.wang2025class}{ICDM'25})}}}
    & \multicolumn{2}{c|}{\makecell[c]{TSLANet\\\small{(\hyperlink{cite.eldele2024tslanet}{ICML'24})}}}
    & \multicolumn{2}{c|}{\makecell[c]{FC-STGNN\\\small{(\hyperlink{cite.wang2024fully}{AAAI'24})}}}
    & \multicolumn{2}{c|}{\makecell[c]{iTransformer\\\small{(\hyperlink{cite.liu2024itransformer}{ICLR'24})}}}
    & \multicolumn{2}{c|}{\makecell[c]{TimesNet\\\small{(\hyperlink{cite.wu2023timesnet}{ICLR'23})}}}
    & \multicolumn{2}{c|}{\makecell[c]{GPT4TS\\\small{(\hyperlink{cite.zhou2023one}{NIPS'23})}}}
    & \multicolumn{2}{c|}{\makecell[c]{Crossformer\\\small{(\hyperlink{cite.zhang2023crossformer}{ICLR'23})}}}
    & \multicolumn{2}{c}{\makecell[c]{PatchTST\\\small{(\hyperlink{cite.nie2023time}{ICLR'23})}}} \\
    \cmidrule(lr){2-3}
    \cmidrule(lr){4-5}
    \cmidrule(lr){6-7}
    \cmidrule(lr){8-9}
    \cmidrule(lr){10-11}
    \cmidrule(lr){12-13}
    \cmidrule(lr){14-15}
    \cmidrule(lr){16-17}
    \cmidrule(lr){18-19}
    \cmidrule(lr){20-21}
    Metric
    & MSE $\downarrow$ & MAE $\downarrow$
    & MSE $\downarrow$ & MAE $\downarrow$
    & MSE $\downarrow$ & MAE $\downarrow$
    & MSE $\downarrow$ & MAE $\downarrow$
    & MSE $\downarrow$ & MAE $\downarrow$
    & MSE $\downarrow$ & MAE $\downarrow$
    & MSE $\downarrow$ & MAE $\downarrow$
    & MSE $\downarrow$ & MAE $\downarrow$
    & MSE $\downarrow$ & MAE $\downarrow$
    & MSE $\downarrow$ & MAE $\downarrow$ \\
    \midrule
    ECL
    & \underline{\textcolor{blue!80!black}{0.162}} & \underline{\textcolor{blue!80!black}{0.256}}
    & 0.167 & 0.264
    & 0.229 & 0.334
    & \textbf{\textcolor{red!80!black}{0.161}} & \textbf{\textcolor{red!80!black}{0.254}}
    & 0.245 & 0.345
    & 0.179 & 0.270
    & 0.191 & 0.294
    & 0.167 & 0.263
    & 0.184 & 0.283
    & 0.203 & 0.294 \\
    ETTh1
    & \textbf{\textcolor{red!80!black}{0.408}} & \textbf{\textcolor{red!80!black}{0.430}}
    & 0.449 & 0.438
    & 0.750 & 0.636
    & \underline{\textcolor{blue!80!black}{0.422}} & 0.440
    & 0.751 & 0.645
    & 0.493 & 0.474
    & 0.460 & 0.454
    & 0.431 & \underline{\textcolor{blue!80!black}{0.432}}
    & 0.569 & 0.542
    & 0.447 & 0.448  \\
    ETTh2
    & \textbf{\textcolor{red!80!black}{0.313}} & \textbf{\textcolor{red!80!black}{0.372}}
    & 0.385 & 0.407
    & 0.758 & 0.624
    & \underline{\textcolor{blue!80!black}{0.330}} & \underline{\textcolor{blue!80!black}{0.384}}
    & 0.597 & 0.565
    & 0.389 & 0.411
    & 0.408 & 0.422
    & 0.360 & 0.399
    & 2.375 & 1.213
    & 0.380 & 0.409 \\
    ETTm1
    & \textbf{\textcolor{red!80!black}{0.349}} & \textbf{\textcolor{red!80!black}{0.384}}
    & 0.384 & 0.395
    & 0.455 & 0.470
    & 0.360 & 0.391
    & 0.525 & 0.510
    & 0.411 & 0.412
    & 0.410 & 0.417
    & \underline{\textcolor{blue!80!black}{0.354}} & \underline{\textcolor{blue!80!black}{0.384}}
    & 0.546 & 0.526
    & 0.389 & 0.403   \\
    ETTm2
    & \textbf{\textcolor{red!80!black}{0.259}} & \textbf{\textcolor{red!80!black}{0.322}}
    & 0.276 & 0.324
    & 0.371 & 0.413
    & \underline{\textcolor{blue!80!black}{0.261}} & \underline{\textcolor{blue!80!black}{0.323}}
    & 0.357 & 0.407
    & 0.292 & 0.336
    & 0.295 & 0.336
    & 0.265 & 0.326
    & 1.122 & 0.939
    & 0.290 & 0.333  \\
    Exchange
    & \textbf{\textcolor{red!80!black}{0.360}} & \textbf{\textcolor{red!80!black}{0.404}}
    & 0.393 & 0.423
    & 1.552 & 0.960
    & \underline{\textcolor{blue!80!black}{0.364}} & 0.409
    & 2.140 & 1.128
    & 0.373 & 0.414
    & 0.413 & 0.440
    & 0.369 & \underline{\textcolor{blue!80!black}{0.407}}
    & 0.931 & 0.702
    & 0.395 & 0.419   \\
    \bottomrule
    \end{tabular}%
}
\caption{Multivariate forecasting results with prediction lengths $\in \{96, 192, 336, 720\}$. Results are averaged from all prediction lengths. The best results are in \textbf{\textcolor{red!80!black}{red}}, and the second-best results are \underline{\textcolor{blue!80!black}{blue}}. Full results can be found in Table~\ref{tab:fore_full_result}.}
\label{tab:fore_result}
\end{table*}

\section{Experiments}

In this section, we evaluate the efficacy of PRISM on time series classification and forecasting tasks.
We show that our PRISM can serve as a unified model with competitive performance on these tasks.

\subsection{Classification}

\subsubsection{Datasets and Preprocessing}

We examine the classification ability of PRISM on a total of 102 datasets,
including 78 univariate UCR datasets~\cite{dau2019ucr}, 21 multivariate UEA datasets~\cite{bagnall2018uea}.
We also include another 3 datasets, \textit{i.e.}, two biomedical datasets, namely, Sleep-EDF dataset~\cite{goldberger2000physiobank}
for EEG-based sleep stage classification and ISRUC-S3~\cite{khalighi2016isruc} sleep staging evaluation,
and one human activity recognition (HAR) dataset, namely UCI-HAR~\cite{anguita2013public}.
These datasets have different characteristics and they span a wide range of time series applications.

Following previous work~\cite{eldele2024tslanet}, the UCR and UEA datasets are provided with predefined train/test splits.
We further partition the training set into 80\% for training and 20\% for validation.
Hyperparameters are tailored to the characteristics of each dataset.
For the remaining datasets, we adopt a randomized segmentation strategy, dividing the data into 60\% for training,
20\% for validation, and 20\% for testing~\cite{wang2024fully,wang2025class}.

\subsubsection{Baselines}

We select ten state-of-the-art baselines, covering representative Transformer-based, GNN-based, and CNN-based methods,
including APTF~\cite{zhang2026amortized}, CA-STGCL~\cite{wang2025class}, TSLANet~\cite{eldele2024tslanet}, FC-STGNN~\cite{wang2024fully},
iTransformer~\cite{liu2024itransformer}, TimesNet~\cite{wu2023timesnet}, GPT4TS~\cite{zhou2023one}, Crossformer~\cite{zhang2023crossformer},
PatchTST~\cite{nie2023time}, and TS2Vec~\cite{yue2022ts2vec}.

\subsubsection{Results}

Table~\ref{tab:class_result} shows the classification results, where our proposed PRISM achieves superior performance compared with state-of-the-art baselines.
For example, on the UCI-HAR dataset, PRISM outperforms the Transformer-based models Crossformer and PatchTST by 8.55\% and 11.54\%, respectively,
while similar advantages can also be consistently observed across other datasets.
Similarly, although GNN-based models, such as CA-STGCL, generally achieve stronger classification performance
than Transformer-based models by explicitly modeling inter-sensor relationships, they still consistently underperform PRISM,
further demonstrating the effectiveness of convolution-based architectures for classification tasks.
In addition, compared with other representative approaches, including APTF, TSLANet, TimesNet, GPT4TS, and TS2Vec,
PRISM consistently achieves superior performance across a wide range of classification benchmarks.

From a broader perspective, different methods exhibit distinct strengths across benchmarks.
Transformer-based models achieve competitive performance on certain datasets, particularly those with relatively regular temporal patterns,
but their performance varies considerably across different classification scenarios.
GNN-based methods benefit from explicitly modeling sensor-level interactions and generally achieve strong classification performance.
APTF achieves strong performance on certain datasets such as UCR Archive, but its effectiveness degrades on more challenging benchmarks.
Similarly, TS2Vec performs well on relatively simple datasets, whereas its performance declines on more challenging benchmarks such as ISRUC-S3.
Notably, as a representative CNN-based model, TSLANet consistently ranks among the top-performing baselines across all datasets,
further demonstrating the effectiveness of convolution-based architectures for classification tasks.
Overall, these results further demonstrate the strong adaptability of PRISM across diverse time series classification scenarios.

\subsection{Forecasting}

\subsubsection{Datasets and Preprocessing}

To assess the efficacy of PRISM in forecasting tasks, we conduct comprehensive evaluations on six benchmark datasets,
\textit{i.e.}, four ETT datasets (ETTh1, ETTh2, ETTm1, ETTm2) that encompass a range of scenarios in electricity transformer temperature,
Electricity (ECL) featuring electricity consumption data,
and Exchange that encompasses fluctuating currency exchange rates.

We divide these datasets into training, validation, and test sets with a ratio of 70/10/20,
following the experimental protocol of previous works~\cite{wu2023timesnet,eldele2024tslanet} to ensure a fair comparison.

\subsubsection{Baselines}

We compare PRISM against a variety of state-of-the-art baselines.
Specifically, we consider Transformer-based models (iTransformer, Crossformer, PatchTST),
GNN-based models (TimeFilter~\cite{hu2025timefilter}, CA-STGCL, FC-STGNN), convolution-based models (TSLANet),
and general-purpose time series models (TimesNet, GPT4TS).
Similar to previous works~\cite{zhou2023one,eldele2024tslanet}, we set the look-back window to
336 for the ETT datasets and 96 for the ECL and Exchange datasets.

\subsubsection{Results}

We present the forecasting results on the benchmark datasets in Table~\ref{tab:fore_result}.
PRISM demonstrates consistently superior forecasting performance, achieving the best results on five out of six datasets.
For example, on ETTh2, PRISM surpasses the state-of-the-art TSLANet by 5.15\% and 3.13\% in terms of MSE and MAE, respectively.
On the ECL dataset, PRISM reduces the MSE by 9.50\% compared with the representative
Transformer-based model iTransformer and achieves substantially lower prediction errors than Crossformer and PatchTST.
These observations, together with the strong performance of TSLANet across multiple benchmarks, further highlight
the effectiveness of convolution-based architectures for modeling temporal dynamics in forecasting tasks.

Moreover, GPT4TS achieves competitive performance on several benchmarks, benefiting from the strong representation capability
of pretrained GPT models for capturing complex temporal patterns and long-range dependencies.
TimeFilter leverages adaptive graph-based dependency modeling to filter irrelevant correlations while preserving key interactions,
achieving competitive forecasting performance.
In contrast, CA-STGCL and FC-STGNN exhibit relatively poor forecasting performance, as they are less effective in modeling long-range dependencies.
Despite the strong performance of existing methods, PRISM consistently ranks among the top-performing methods across most benchmarks, demonstrating its effectiveness in capturing complex temporal dynamics.
Overall, these results further validate the robustness and generalization capability of PRISM across datasets with diverse characteristics.

\subsection{Model Analyses}

\subsubsection{Ablation Experiment}

In Table~\ref{tab:ablation}, we assess the contribution of different components in PRISM by individually removing them from the full model.
Notably, removing the Bottleneck Adaptive Spectral Block (BASB) (\textit{i.e.}, w/o BASB) leads to a noticeable performance degradation,
particularly on forecasting tasks. For classification tasks on the ISRUC-S3 and Epilepsy datasets,
the accuracy drops to 83.95\% and 97.94\%, respectively. Similarly, its removal increases the MSE to 0.166 and 0.363 on the ECL and ETTm1 datasets.
These results demonstrate the critical role of BASB in extracting frequency-domain representations and modeling long-range temporal dependencies.

The impact of the Asymmetric Partial-Mixing Block (APMB) differs from BASB.
While its effect on forecasting tasks is relatively less pronounced, it plays a more important role in classification tasks.
For instance, removing APMB results in lower classification accuracy on the ISRUC-S3 dataset (79.12\%) than removing BASB,
whereas the corresponding forecasting performance on ETTm1 (0.356) remains better than that of the w/o BASB variant.
This observation highlights the essential role of APMB in capturing local temporal patterns and fine-grained discriminative features.
The effectiveness of the shuffle operation within APMB is similarly validated,
as its removal consistently leads to performance degradation across both tasks.

\begin{table}[htbp]
\centering
\resizebox{\linewidth}{!}{%
\begin{tabular}{l|cc|cc}
\toprule
\multirow{2}{*}{\textbf{Variant}} &
\multicolumn{2}{c|}{\textbf{Classification}} &
\multicolumn{2}{c}{\textbf{Forecasting (MSE)}} \\
& ISRUC-S3 & Epilepsy & ECL  & ETTm1    \\
\midrule
w/o BASB          & 83.95 &  97.94 & 0.166 & 0.363 \\
w/o APMB          & 79.12 &  95.88 & 0.164 & 0.356 \\
w/o Shuffle       & 83.45 &  98.21 & 0.164 & 0.352  \\
\midrule
Complete          & \textbf{84.23} &  \textbf{98.55} & \textbf{0.162} & \textbf{0.349}  \\
\bottomrule
\end{tabular}
}
\caption{Ablation study of different variants on classification and forecasting tasks.}
\label{tab:ablation}
\end{table}

\subsubsection{Sensitivity Analysis}

We conduct a sensitivity analysis on the Mallat, MoteStrain, ETTh1, ETTh2 datasets with PRISM to investigate the impact of two key hyperparameters:
the split ratio $\alpha$ and $r$ in BASB and APMB, respectively.

\begin{figure}[htbp]
    \centering
    \begin{subfigure}[b]{0.49\linewidth}
        \centering
        \includegraphics[width=\textwidth]{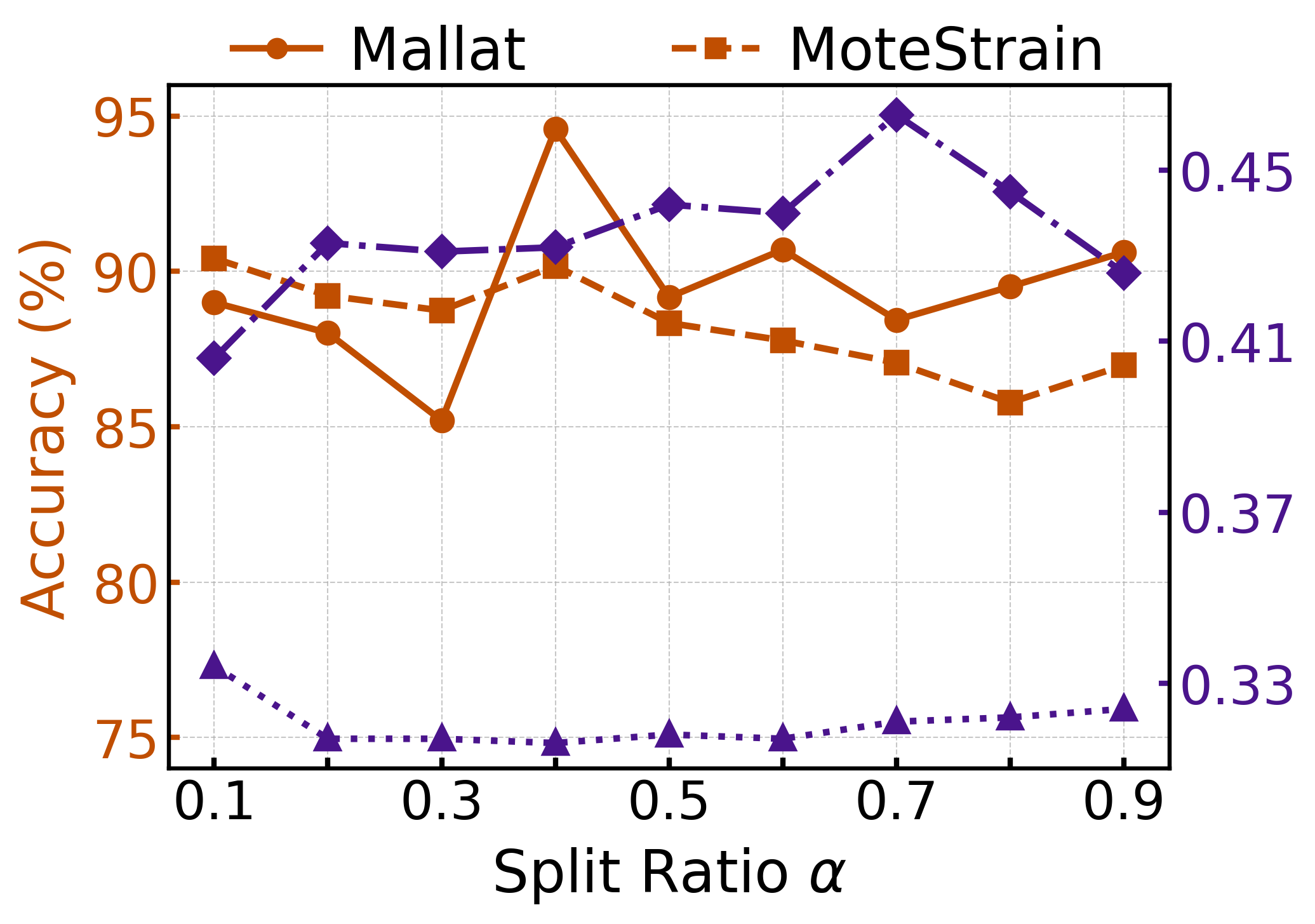}
        \caption{Split Ratio $\alpha$}
        \label{fig:sen_basb}
    \end{subfigure}
    \hfill
    \begin{subfigure}[b]{0.49\linewidth}
        \centering
        \includegraphics[width=\textwidth]{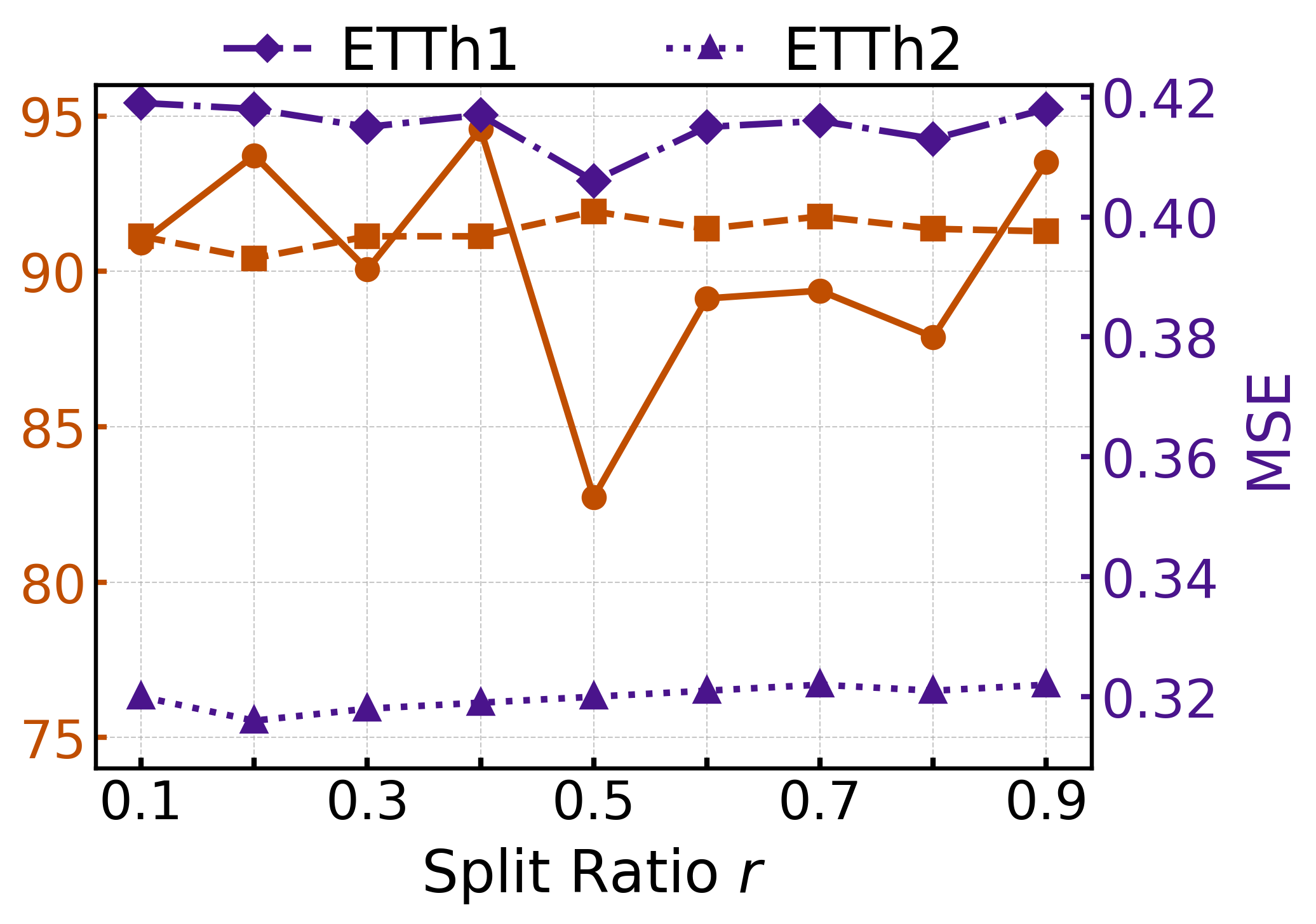}
        \caption{Split Ratio $r$}
        \label{fig:sen_apmb}
    \end{subfigure}
    \caption{The sensitivity analysis of split ratio $\alpha$ in BASB and $r$ in APMB.}
    \label{fig:1x2}
\end{figure}

First, to investigate the impact of the split ratio $\alpha$ in BASB, we vary $\alpha$ from 0.1 to 0.9.
As shown in Fig.~\ref{fig:sen_basb}, $\alpha$ exhibits different effects across tasks:
classification performance on Mallat and MoteStrain shows noticeable fluctuations, while forecasting results on ETTh1 and ETTh2 exhibit different levels of sensitivity.
These results indicate that frequency partitioning plays a crucial role in shaping spectral representations across different tasks.

Then, to explore the impact of the split ratio $r$ in APMB, we also vary $r$ from 0.1 to 0.9, as illustrated in Fig.~\ref{fig:sen_apmb}.
The influence of $r$ is moderate on classification, where Mallat shows local variations while MoteStrain remains relatively stable,
whereas forecasting remains largely consistent across settings.
These results indicate higher sensitivity of classification to channel partitioning, validating the effectiveness of the proposed strategy.

\subsubsection{Complexity Analysis}
\label{sec:model_comple}

\begin{figure}[htbp]
    \centering
    \includegraphics[width=0.99\linewidth]{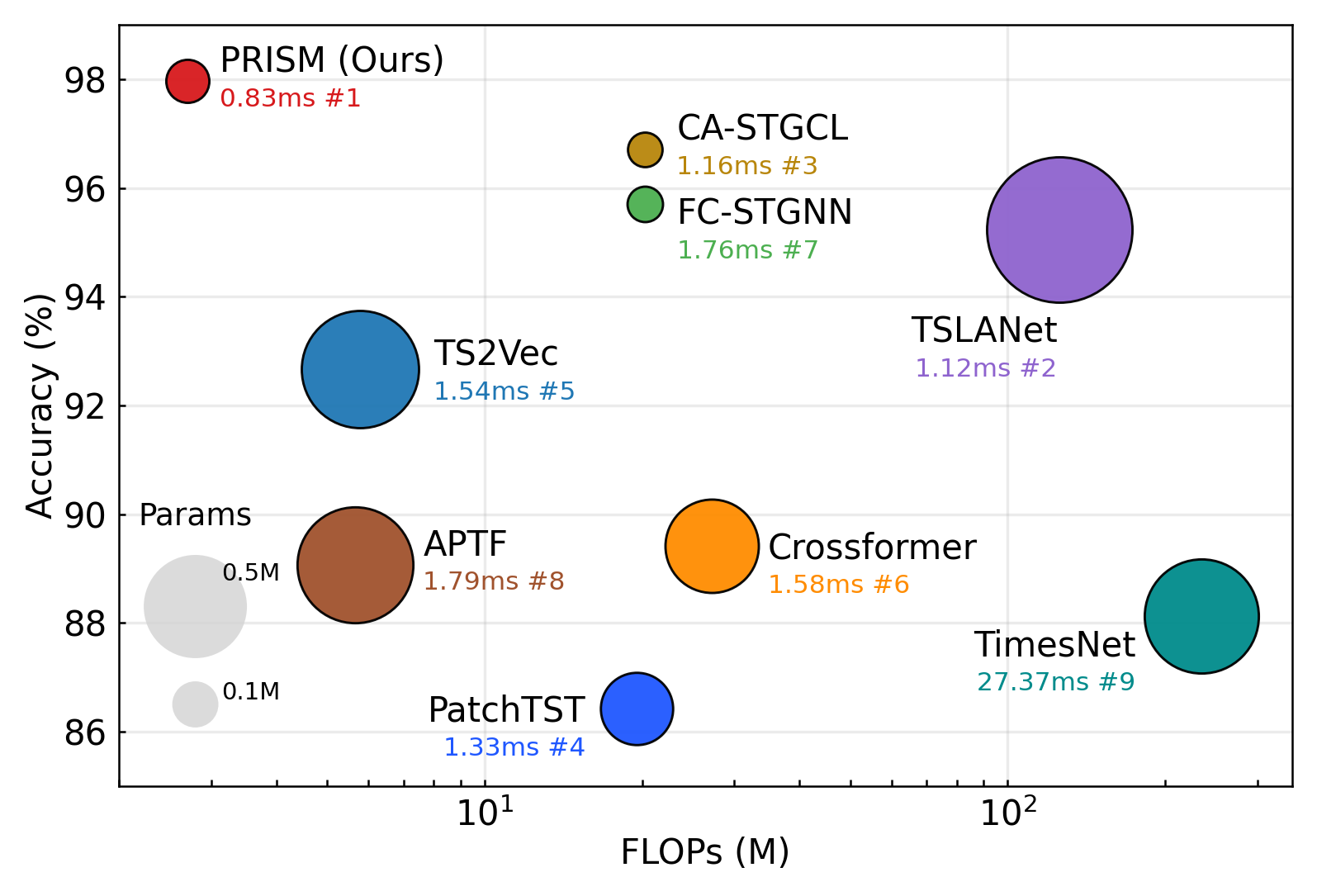}
    \caption{PRISM vs. baselines in terms of the FLOPs, inference time, the number of parameters against the accuracy of the UCI-HAR dataset.}
    \label{fig:compl_analy}
\end{figure}

We compare the complexity of PRISM with several state-of-the-art models,
including APTF, CA-STGCL, TSLANet, FC-STGNN, TimesNet, Crossformer, PatchTST, and TS2Vec, in terms of FLOPs,
inference time, the number of parameters, and classification accuracy on the UCI-HAR dataset, as shown in Fig.~\ref{fig:compl_analy},
where the bubble size represents the number of parameters
and the annotation below each model name reports the inference time together with its speed ranking among all compared methods.
PRISM demonstrates superior efficiency and accuracy, achieving the highest accuracy with the
lowest computational and inference time footprint among the compared models.

Notably, it requires 97.8\% fewer FLOPs and 91.2\% fewer parameters than TSLANet,
while achieving a 2.72\% higher accuracy. Compared with FC-STGNN,
PRISM reduces FLOPs by 86.6\% while delivering a 2.25\% improvement in accuracy, with only a marginal increase in model parameters.
Furthermore, compared with PatchTST, PRISM achieves a 37.6\% reduction in inference time while improving accuracy by 11.54\%.
These results clearly demonstrate the computational efficiency of PRISM and highlight its ability to achieve superior performance
with substantially lower computational cost, making it a highly efficient solution for practical time series analysis.

\section{Conclusion}

In this paper, we introduce PRISM, a partial mixing and frequency-aware framework for MTS analysis,
aiming to address the high computational cost and efficiency limitations of existing time series models.
Specifically, we propose a bottleneck adaptive spectral block, which employs learnable complex-valued
filters to selectively refine informative low-frequency components while applying lightweight global scaling
to high-frequency regions, enabling effective modeling of long-range temporal dependencies.
Furthermore, we develop an asymmetric partial-mixing block, which first partitions channels into evolved and untouched subsets.
The evolved channels are processed by depthwise separable convolutions, while channel shuffle and pointwise convolution are
subsequently employed to facilitate information exchange and efficient feature integration across channels.
Extensive experiments demonstrate that PRISM consistently outperforms
existing methods across diverse datasets while maintaining remarkably low computational overhead.

\section*{Acknowledgments}
This work is supported in part by grants from the National Natural Science Foundation of China 62072282 and 62402285.

\bigskip

\bibliography{aaai2027}

\newpage
\appendix

\twocolumn[
\begin{@twocolumnfalse}
    \begin{center}
        {\LARGE\bfseries Supplementary Materials}
    \end{center}
    \vspace{1em}
\end{@twocolumnfalse}
]


\section{Role of Frequency-Domain Processing in Modeling Long-Range Dependencies}

Fourier transforms, employed in the proposed Bottleneck Adaptive Spectral Block (BASB),
provide an effective mechanism for modeling both long-range and short-range temporal dependencies in time series.
Given an input signal $x(t)$, its Fourier Transform (FT) is defined as
\begin{equation}
    X(f)=\int_{-\infty}^{\infty}x(t)e^{-j2\pi ft}dt
\end{equation}
where $X(f)$ denotes the frequency-domain representation of the signal, $f$ represents frequency,
and $t$ denotes time. By transforming the signal into the frequency domain, the FT provides a
global representation of the entire sequence. In general, low-frequency components capture slowly varying global trends
and long-term temporal patterns, whereas high-frequency components characterize local fluctuations and short-term variations.

Unlike time-domain methods that model long-range dependencies through interactions between distant timestamps,
frequency-domain representations naturally aggregate information from the entire sequence into spectral components.
Consequently, long-term temporal patterns can be efficiently captured by manipulating informative low-frequency components.
Motivated by this property, BASB explicitly decomposes the spectrum into low-frequency and high-frequency regions:
\begin{equation}
    X(f)=\left[X_l(f), X_h(f)\right]
\end{equation}
where $X_l(f)$ and $X_h(f)$ denote the low-frequency and high-frequency components, respectively.

For the low-frequency region, BASB applies learnable complex-valued filters to perform fine-grained spectral modulation:
\begin{equation}
    Y_l(f)=W_l(f;\theta)\odot X_l(f)
\end{equation}
where $W_l(f;\theta)$ denotes the learnable complex-valued filter, $\theta$ represents its parameters,
and $\odot$ denotes element-wise multiplication. Since low-frequency components mainly encode global temporal trends,
this operation enables BASB to adaptively emphasize informative long-range patterns while suppressing irrelevant spectral responses.

For the high-frequency region, BASB adopts a lightweight global scaling operation:
\begin{equation}
Y_h(f)=s_h \cdot X_h(f)
\end{equation}
where $s_h$ is a learnable scaling factor for the high-frequency components.
This design preserves local fluctuations and short-term variations with negligible computational overhead,
avoiding the excessive cost of applying fine-grained filters to the entire spectrum.

The processed low-frequency and high-frequency components are then combined as
\begin{equation}
    Y(f)=\left[Y_l(f), Y_h(f)\right]
\end{equation}
After spectral modulation, the inverse Fourier transform is applied to convert the filtered representation back to the time domain:
\begin{equation}
    y(t)=\int_{-\infty}^{\infty}Y(f)e^{j2\pi ft}df
\end{equation}
This signal now encapsulates the learned dependencies, ready for further processing or as an input to subsequent model layers.

During training, the learnable parameters in BASB are optimized jointly with the entire network by minimizing the task-specific objective:
\begin{equation}
    \theta^{*} = \arg\min_{\theta} L(\hat{y},y)
\end{equation}
where $\hat{y}$ and $y$ denote the predicted and ground-truth outputs, respectively.
Through this optimization process, BASB learns to enhance task-relevant spectral components across different frequency regions.


\section{Experimental Setup}

\subsection{Implementation Details}

PRISM is implemented in PyTorch 2.1.0 with CUDA 12.1 and trained on eight NVIDIA A30 GPUs.
We employ AdamW as the optimizer with a learning rate of $10^{-3}$ and a weight decay of $10^{-4}$.
The model is trained for 120 epochs on classification tasks and 10 epochs on forecasting tasks.
In all experiments, the stride is set to half of the patch size to generate overlapping patches. Results are averaged over five independent runs.

\subsection{Evaluation Metrics}

Model performance was evaluated using standard metrics appropriate to each task. For classification, we reported accuracy;
for forecasting, Mean Squared Error (MSE) and Mean Absolute Error (MAE) were used.

\section{Datasets Detail}

\subsection{Classification}

In our evaluation, we employ five categories of datasets:
\begin{itemize}
    \item \textbf{UCR datasets:} The UCR Time Series Classification Archive is one of the most widely used benchmarks for time series classification,
    it consists of 78 diverse univariate datasets covering a wide range of domains.
    This diversity provides a comprehensive evaluation of PRISM
    and demonstrates its generalization capability across different scenarios.
    \item \textbf{UEA datasets:} We also incorporate datasets from the University of East Anglia (UEA) Time Series Classification repository,
    which provides a diverse collection of multivariate time series datasets. We preprocess 21 datasets spanning various real-world applications,
    including human activity recognition, sensor data analysis, and complex system monitoring.
    More details about the UCR and UEA datasets can be found in \url{https://www.timeseriesclassification.com}.
    \item \textbf{Sleep-EDF dataset:} This dataset consists of polysomnography recordings intended for sleep stage classification.
    It is part of the PhysioNet database and contains polysomnographic sleep recordings that have been widely used for the analysis
    of sleep patterns and sleep stages. For our experiments, we extracted the electroencephalogram (EEG) signals as the input data.
    \item \textbf{ISRUC-S3 dataset:} This dataset consists of overnight polysomnography (PSG) recordings collected for sleep stage classification.
    It contains multiple physiological signals, including electroencephalogram (EEG), electrooculogram (EOG), and electromyogram (EMG),
    which are manually annotated according to standard sleep stages.
    The dataset has been widely adopted as a benchmark for evaluating sleep staging methods. For our analysis, we extracted the brain EEG signals.
    \item \textbf{UCI-HAR dataset:} This dataset was collected from 30 volunteers performing six activities (walking, walking upstairs, walking downstairs, sitting, standing, and laying)
    while wearing a smartphone on the waist. The embedded accelerometer and gyroscope recorded 3-axis linear acceleration and angular velocity signals, respectively.
\end{itemize}
A summary of the characteristics of these three datasets is presented in Table~\ref{tab:dataset_class}.

\begin{table}[htbp]
  \centering
  \setlength{\tabcolsep}{5pt}
  \resizebox{\linewidth}{!}{%
  \begin{tabular}{l|ccccc}
      \toprule
      Dataset      & \# Train  & \# Test  & Length    & \# Channel & \# Class \\
      \midrule
      UCI-HAR      & 5,881     & 2,947   & 128       & 9       & 6        \\
      ISRUC-S3    & 5,153     & 1,719   & 3,000     & 10      & 5        \\
      Sleep-EDF   & 25,612    & 8,910   & 3,000     & 1       & 5        \\
      \bottomrule
  \end{tabular}
  }
\caption{A brief description of the three datasets used in our experiments.}
\label{tab:dataset_class}
\end{table}

\subsection{Forecasting}

We employ a diverse set of forecasting datasets to evaluate the performance of our model across various domains:
\begin{itemize}
    \item \textbf{Electricity:} This dataset contains electricity consumption records from 321 clients, capturing diverse electricity
    usage patterns and supporting the evaluation of long-term electricity demand forecasting models.
    \item \textbf{ETT (Electricity Transformer Temperature) datasets:} The ETTh1, ETTh2, ETTm1, and ETTm2 datasets contain electricity transformer
    oil temperature and load measurements, supporting the forecasting of future values from historical observations. These datasets vary in temporal granularity, with
    `h' representing hourly recordings and `m' representing 15-minute interval recordings, thereby providing forecasting benchmarks across different temporal resolutions.
    \item \textbf{Exchange Rate:} This dataset contains daily exchange rates of multiple currencies against the US dollar,
    supporting the forecasting of future exchange rate movements based on historical observations.
\end{itemize}
We describe the characteristics of these datasets in Table~\ref{tab:dataset_fore}.

\begin{table}[htbp]
  \centering
  \setlength{\tabcolsep}{5pt}
  \resizebox{\linewidth}{!}{%
  \begin{tabular}{l|c|c|c|c}
      \toprule
      Dataset      & Dim    & Dataset Size            & Frequency &  Information   \\
      \midrule
      ECL          & 321       & (18317, 2633, 5261)  & Hourly    & Electricity      \\
      ETTh1/2      &  7        & (8545, 2881, 2881)   & Hourly    & Electricity      \\
      ETTm1/2      &  7        & (34465,11521,11521)  & 15min     & Electricity      \\
      Exchange     &  8        & (5120, 665, 1422)    & Daily     & Economy          \\
      \bottomrule
  \end{tabular}
  }
\caption{Descriptions of the forecasting datasets. \textit{Dim} shows the variate number of each dataset. \textit{Dataset Size} indicates the
    size of the (Train, Validation, Test) split respectively. \textit{Frequency} denotes the sampling interval of time points.}
\label{tab:dataset_fore}
\end{table}

\section{Effect of Channel Ordering}

To investigate the effect of channel ordering on partial-mixing design, we evaluate two alternative strategies.
Specifically, Permuted applies a fixed channel permutation before partial mixing,
while Random randomly assigns channels to the convolution and identity paths.
As shown in Table~\ref{tab:channel_ordering}, our default strategy achieves the best results across all four datasets,
demonstrating the importance of channel ordering and the effectiveness of the default assignment.

\begin{table}[htbp]
\centering
\resizebox{\linewidth}{!}{%
\begin{tabular}{l|cc|cc}
\toprule
\multirow{2}{*}{\textbf{Strategy}} &
\multicolumn{2}{c|}{\textbf{Classification}} &
\multicolumn{2}{c}{\textbf{Forecasting (MSE)}} \\
& UCI-HAR & ISRUC-S3  & ETTh1  & ETTm1    \\
\midrule
Random     & 92.16 &  78.53 & 0.477 & 0.418 \\
Permuted   & 96.17 &  83.18 & 0.414 & 0.354 \\
\midrule
Default    & \textbf{97.96} & \textbf{84.23} & \textbf{0.408} & \textbf{0.349}  \\
\bottomrule
\end{tabular}
}
\caption{Performance comparison of different channel assignment strategies.}
\label{tab:channel_ordering}
\end{table}

\section{Detailed Experimental Results}
\label{sec:app_train_algor}

\begin{table}[htbp]
\centering
\begin{tabular}{c|ccc}
\toprule
\multirow{2}{*}{Indicators}
& \multicolumn{3}{c}{UCI-HAR} \\
& FLOPs/M
& Params/K
& Inference/ms  \\
\midrule
TS2Vec        & 5.79     & 0.645  & 1.54               \\
PatchTST      & 19.50    & 0.245  & 1.33               \\
Crossformer   & 27.15    & 0.409  & 1.58               \\
TimesNet      & 234.38   & 0.611  & 27.37              \\
FC-STGNN      & 20.27    & 0.059  & 1.76               \\
TSLANet       & 125.69   & 0.992  & 1.12               \\
CA-STGCL      & 20.25    & \textbf{0.056}  & 1.16      \\
APTF          & 5.65     & 0.630  & 1.79               \\
\midrule
Ours          & \textbf{2.706}  & 0.087  & \textbf{0.83}   \\
\bottomrule
\end{tabular}
\caption{Complexity Analysis on UCI-HAR datasets.}
\label{tab:efficiency}
\end{table}

The detailed complexity analysis results are reported in Table~\ref{tab:efficiency}.
The full results on the UCR and UEA datasets are presented in Table~\ref{tab:UCR_result} and Table~\ref{tab:UEA_result}, respectively,
while the complete forecasting results on all benchmark datasets are provided in Table~\ref{tab:fore_full_result}.





\begin{table*}[htbp]
\centering
    \footnotesize
    \resizebox{\textwidth}{!}{%
    \begin{tabular}{c|c|c|c|c|c|c|c|c|c|c|c}
    \toprule
    \makecell[c]{Models}
    & \multicolumn{1}{c|}{\makecell[c]{PRISM}}
    & \multicolumn{1}{c|}{\makecell[c]{APTF}}
    & \multicolumn{1}{c|}{\makecell[c]{CA-STGCL}}
    & \multicolumn{1}{c|}{\makecell[c]{TSLANet}}
    & \multicolumn{1}{c|}{\makecell[c]{FC-STGNN}}
    & \multicolumn{1}{c|}{\makecell[c]{iTransformer}}
    & \multicolumn{1}{c|}{\makecell[c]{TimesNet}}
    & \multicolumn{1}{c|}{\makecell[c]{GPT4TS}}
    & \multicolumn{1}{c|}{\makecell[c]{Crossformer}}
    & \multicolumn{1}{c|}{\makecell[c]{PatchTST}}
    & \multicolumn{1}{c}{\makecell[c]{TS2Vec}} \\
    \midrule
    Adiac                          & 63.68  & \textbf{\textcolor{red!80!black}{79.28}} & 26.87 & 42.71  & 40.92 & 32.23  & 35.81 & 21.99  & 28.90 & 51.15  &  \underline{\textcolor{blue!80!black}{72.38}}     \\
    ArrowHead                      & \textbf{\textcolor{red!80!black}{82.29}}  & 79.43 & 58.63 & 70.86  & 39.43 & \underline{\textcolor{blue!80!black}{80.57}}  & 61.14 & 62.86  & 62.29 & 65.14  &  79.43     \\
    Beef                           & \textbf{\textcolor{red!80!black}{83.33}}  & 56.67  &  66.67   & 60.00  & 46.67   & 50.00 & 53.33 & 36.67 & 36.67 & 50.00  & \underline{\textcolor{blue!80!black}{76.67}} \\
    BeetleFly                      & \textbf{\textcolor{red!80!black}{90.00}}  & 70.00 & 50.00 & 80.00  & 70.00 & \underline{\textcolor{blue!80!black}{90.00}}  & 75.00 & 90.00  & 85.00 & 80.00  &  60.00     \\
    BirdChicken                    & \textbf{\textcolor{red!80!black}{90.00}}  & 70.00 &  70.00    & \underline{\textcolor{blue!80!black}{80.00}}  & 70.00  & 75.00 & 75.00 & 70.00 & 60.00 & 75.00  & 80.00 \\
    CBF                            & \underline{\textcolor{blue!80!black}{97.89}}  & 97.33 &  \textbf{\textcolor{red!80!black}{98.05}}    & 97.00  & 78.89  & 75.89 & 72.89 & 78.00 & 77.89 & 80.00  & 59.22 \\
    Car                            & 83.33  & 81.67 & 63.33 & \underline{\textcolor{blue!80!black}{85.00}}  & 35.00 &  73.33 & 76.67 & 68.33  & 76.67 & 75.00  &  \textbf{\textcolor{red!80!black}{90.00}}     \\
    ChlorineConcentration          & 60.96  & \underline{\textcolor{blue!80!black}{71.93}} &  63.02    & 55.15  & 59.84  & 57.63 & 55.57 & 55.47 & 53.41 & 56.61  & \textbf{\textcolor{red!80!black}{81.90}} \\
    CinCECGTorso                   & 88.62  & 74.28 &  \underline{\textcolor{blue!80!black}{95.59}}    & 83.26  & \textbf{\textcolor{red!80!black}{96.67}}  & 74.49 & 75.43 & 80.36 & 67.39 & 78.33  & 68.33 \\
    Coffee                         & 96.43  & 96.43 & \textbf{\textcolor{red!80!black}{100.00}} & 96.43  & 71.43 & 96.43  & 89.29 & 67.86  & 96.43 & \underline{\textcolor{blue!80!black}{100.00}} &  92.86     \\
    Computers                      & \textbf{\textcolor{red!80!black}{74.00}}  & 68.80 & 70.29 & \underline{\textcolor{blue!80!black}{71.60}}  & 67.20 & 52.40  & 65.60 & 57.20  & 65.60 & 64.80  &  46.80     \\
    CricketX                       & \underline{\textcolor{blue!80!black}{68.97}}  & 67.18 & 46.61 & \textbf{\textcolor{red!80!black}{71.28}}  & 54.87 & 45.64  & 59.74 & 54.36  & 59.74 & 62.56  &  45.64     \\
    CricketY                       & \underline{\textcolor{blue!80!black}{71.54}}  & 70.77 & 59.18 & \textbf{\textcolor{red!80!black}{73.08}}  & 61.28 & 49.74  & 59.49 & 57.18  & 58.72 & 63.85  &  46.67     \\
    CricketZ                       & \underline{\textcolor{blue!80!black}{72.31}}  & 68.72 & 50.78 & \textbf{\textcolor{red!80!black}{75.64}}  & 57.44 & 44.62  & 61.03 & 50.77  & 63.85 & 66.41  &  46.92     \\
    DistalPhalanxOutlineAgeGroup   & \underline{\textcolor{blue!80!black}{81.29}}  & 74.82 &  \textbf{\textcolor{red!80!black}{85.94}}    & 74.82  & 74.10  & 76.98 & 61.15 & 67.66 & 74.82 & 75.54  & 68.34 \\
    DistalPhalanxOutlineCorrect    & 77.54  & \underline{\textcolor{blue!80!black}{79.35}} &  \textbf{\textcolor{red!80!black}{81.46}}    & 78.26 & 76.45  & 77.90 & 60.87 & 60.87 & 74.64 & 75.00  & 77.54 \\
    DistalPhalanxTW                & \textbf{\textcolor{red!80!black}{71.94}} & 66.91 &  57.88    & 68.35  & 67.63  & \underline{\textcolor{blue!80!black}{70.50}} & 55.40 & 67.63 & 68.35 & 69.06  & 69.78 \\
    Earthquakes                    & \textbf{\textcolor{red!80!black}{74.82}} & 73.38 &  \underline{\textcolor{blue!80!black}{74.82}}    & 74.82  & 74.82  & 73.38 & 33.09 & 50.36 & 70.50 & 71.22  & 72.66 \\
    ECG200                         & \textbf{\textcolor{red!80!black}{87.00}}  & 86.00 &  86.00    & 85.00  & 78.00  & 84.00 & 34.00 & 79.00 & \underline{\textcolor{blue!80!black}{87.00}} & 87.00  & 79.00 \\
    ECG5000                        & 93.71  & 93.64 &  92.61    & \underline{\textcolor{blue!80!black}{93.89}}  & 93.60  & 93.78 & 89.67 & 93.40 & \textbf{\textcolor{red!80!black}{94.16}} & 91.24  & 92.24 \\
    ElectricDevices                & 70.21  & 70.48 &  \underline{\textcolor{blue!80!black}{70.89}} & \textbf{\textcolor{red!80!black}{74.39}}  & 68.32 &  59.03 & 67.14 & 59.76  & 62.22 & 65.56  &  56.98     \\
    FaceAll                        & 83.31  & \textbf{\textcolor{red!80!black}{91.83}} &  73.39    & 75.21  & 72.60  & \underline{\textcolor{blue!80!black}{84.20}} & 58.88 & 68.46 & 76.33 & 74.26  & 74.64 \\
    FaceFour                       & \textbf{\textcolor{red!80!black}{96.59}}  & 62.50 & \underline{\textcolor{blue!80!black}{94.32}} & 94.32  & 92.05 & 71.59  & 85.23 & 87.50  & 82.95 & 87.50  &  63.64     \\
    FacesUCR                       & 82.15  & \textbf{\textcolor{red!80!black}{90.83}} &  65.90    & 78.82  & 76.83  & 69.27 & 37.51 & 64.10 & \underline{\textcolor{blue!80!black}{83.02}} & 81.27  & 71.02 \\
    Fish                           & 81.71  & \textbf{\textcolor{red!80!black}{93.71}} & 64.01 & 83.43  & 75.43 & 80.57  & 79.43 & 77.14  & 80.00 & 82.29  &  \underline{\textcolor{blue!80!black}{84.57}}     \\
    FordA                          & \underline{\textcolor{blue!80!black}{91.14}} & 90.76 &  84.76    & 81.66  & 83.33  & 81.67 & \textbf{\textcolor{red!80!black}{91.97}} & 83.11 & 91.14 & 90.68  & 84.24 \\
    FordB                          & 75.68  & \underline{\textcolor{blue!80!black}{77.78}} &  66.67    & 65.43  & 67.16  & 70.62 & \textbf{\textcolor{red!80!black}{78.64}} & 70.25 & 76.67 & 76.79  & 68.27 \\
    GunPoint                       & \textbf{\textcolor{red!80!black}{99.33}}  & 98.67 &  \underline{\textcolor{blue!80!black}{98.83}}    & 97.33  & 94.67  & 78.00 & 71.33 & 76.67 & 82.00 & 79.33  & 90.67 \\
    Ham                            & \textbf{\textcolor{red!80!black}{81.71}}  & 75.24 & 74.29 & 69.52  & 61.91 &  79.05 & 78.10 & 70.48  & 74.29 & \underline{\textcolor{blue!80!black}{80.95}}  &  65.71     \\
    HandOutlines                   & 90.00  & 90.00 &  88.58    & \textbf{\textcolor{red!80!black}{91.62}}  & 90.00  & \underline{\textcolor{blue!80!black}{91.62}} & 88.92 & 88.92 & 87.30 & 89.46  & 86.21 \\
    Haptics                        & 42.21  & 43.18 & 42.89 &  44.48 & \textbf{\textcolor{red!80!black}{47.40}} & 45.78  & 46.10 & 38.31  & 46.10 & \underline{\textcolor{blue!80!black}{47.08}}  &  43.51     \\
    Herring                        & \underline{\textcolor{blue!80!black}{67.19}}  & 60.94 &  65.62   & 51.56  & 59.38 & 59.38 & 59.38 & 62.50 & 59.38 & \textbf{\textcolor{red!80!black}{70.31}}  & 59.38 \\
    InlineSkate                    & 31.82  & \textbf{\textcolor{red!80!black}{37.45}}  &  24.31    & 24.54  & 28.00  & 25.45 & 27.45 & \underline{\textcolor{blue!80!black}{32.18}} & 27.09 & 28.73  & 19.64 \\
    InsectWingbeatSound            & 59.10  & 49.39 &  58.18    & 53.18  & 56.32  & 62.88 & 59.14 & 63.99 & \textbf{\textcolor{red!80!black}{64.70}} & \underline{\textcolor{blue!80!black}{64.49}}  & 58.18 \\
    ItalyPowerDemand               & \underline{\textcolor{blue!80!black}{96.79}}  & 95.92  &  96.44    & 94.27  & 91.16  & \textbf{\textcolor{red!80!black}{97.08}} & 50.15 & 87.66 & 96.60 & 95.63  & 96.60 \\
    LargeKitchenAppliances         & \underline{\textcolor{blue!80!black}{82.13}}  & 71.20 & 63.90 &  \textbf{\textcolor{red!80!black}{85.07}} & 60.00 & 45.60  & 60.27 & 55.20  & 65.07 & 71.73  & 45.33      \\
    Lightning7                     & \underline{\textcolor{blue!80!black}{80.82}} & 72.60 &  72.60    & \textbf{\textcolor{red!80!black}{82.19}}  & 32.88  & 61.64 & 57.53 & 67.12 & 67.12 & 69.86  & 45.21 \\
    Mallat                         & \underline{\textcolor{blue!80!black}{92.45}} & \textbf{\textcolor{red!80!black}{96.72}} &  81.59    & 87.76  & 89.38  & 76.42 & 70.15 & 83.11 & 70.11 & 85.76  & 91.64 \\
    Meat                           & 90.00  & \textbf{\textcolor{red!80!black}{93.33}} & 90.00 & 88.33  & 81.67 & 66.67  & 83.33 & 45.00  & 40.00 & 73.33  &  \underline{\textcolor{blue!80!black}{93.33}}     \\
    MedicalImages                  & 71.97  & \textbf{\textcolor{red!80!black}{75.53}} & 61.89 & \underline{\textcolor{blue!80!black}{73.03}}  & 63.55 & 65.39  & 68.82 & 65.13  & 73.03 & 71.84  &  67.50     \\
    MiddlePhalanxOutlineAgeGroup   & \underline{\textcolor{blue!80!black}{65.58}}  & 56.49 & \textbf{\textcolor{red!80!black}{73.89}} & 64.94  & 61.04 & 64.94  & 64.29 & 59.09  & 64.29 & 64.94  &  54.55     \\
    MiddlePhalanxOutlineCorrect    & \textbf{\textcolor{red!80!black}{82.82}} & 79.73 &  \underline{\textcolor{blue!80!black}{82.48}}    & 82.13  & 74.23  & 80.41 & 57.04 & 57.73 & 58.76 & 59.79  & 80.07 \\
    MiddlePhalanxTW                & 61.69 & 49.35 &  \underline{\textcolor{blue!80!black}{62.35}}    & 57.79  & 58.44  & \textbf{\textcolor{red!80!black}{62.99}} & 37.66 & 57.79 & 62.34 & 60.39  & 54.55 \\
    MoteStrain                     & \textbf{\textcolor{red!80!black}{92.01}} & 80.03 &  85.12    & \underline{\textcolor{blue!80!black}{86.90}}  & 82.91  & 84.82 & 85.30 & 84.19 & 82.67 & 85.78  & 80.26 \\
    NonInvasiveFetalECGThorax1     & 88.91 & \textbf{\textcolor{red!80!black}{92.47}} &  84.71    & 90.07  & 84.68  & 86.82 & 81.88 & 76.28 & 83.97 & 84.33  & \underline{\textcolor{blue!80!black}{90.48}} \\
    NonInvasiveFetalECGThorax2     & 92.01  & \textbf{\textcolor{red!80!black}{93.38}} &  87.69    & 92.36  & 87.13  & 89.67 & 85.50 & 85.90 & 86.97 & 86.87  & \underline{\textcolor{blue!80!black}{93.13}} \\
    OliveOil                       & 43.33 & \underline{\textcolor{blue!80!black}{70.00}} &  40.00    & 40.00  & 40.00  & 40.00 & 40.00 & 40.00 & 40.00 & 40.00  & \textbf{\textcolor{red!80!black}{80.00}} \\
    OSULeaf                        & \textbf{\textcolor{red!80!black}{83.88}} & 65.70 &  41.02    & \underline{\textcolor{blue!80!black}{68.59}}  & 46.69  & 47.52 & 40.08 & 41.32 & 47.93 & 48.76  & 54.13 \\
    PhalangesOutlinesCorrect       & \textbf{\textcolor{red!80!black}{81.59}} & \underline{\textcolor{blue!80!black}{81.59}} &  79.08    & 80.77  & 76.92  & 69.70 & 65.62 & 62.82 & 72.14 & 67.60  & 78.44 \\
    Plane                          & \underline{\textcolor{blue!80!black}{98.10}} & \textbf{\textcolor{red!80!black}{100.00}} &  98.10    & 98.10  & 98.10  & 97.14 & 53.33 & 92.38 & 98.10 & 97.14  & 95.24 \\
    ProximalPhalanxOutlineAgeGroup & 85.85 & 85.37 &  \underline{\textcolor{blue!80!black}{87.64}}    & 86.34  & 85.37  & 86.34 & 52.68 & 85.37 & \textbf{\textcolor{red!80!black}{88.29}} & 86.83  & 83.41 \\
    ProximalPhalanxOutlineCorrect  & 85.57 & \textbf{\textcolor{red!80!black}{90.03}} &  85.08    & 79.72  & 80.07  & 81.10 & 68.38 & 74.57 & 79.38 & 81.10  & \underline{\textcolor{blue!80!black}{87.29}} \\
    ProximalPhalanxTW              & 80.98 & 81.95 &  \underline{\textcolor{blue!80!black}{82.32}}    & 81.95  & 80.98  & \textbf{\textcolor{red!80!black}{82.44}} & 40.00 & 70.73 & 80.49 & 80.98  & 80.98 \\
    RefrigerationDevices           & 52.00 & \textbf{\textcolor{red!80!black}{53.33}} &  \underline{\textcolor{blue!80!black}{52.85}}    & 52.53  & 48.00  & 36.27 & 52.27 & 43.20 & 44.00 & 43.73  & 34.13 \\
    ScreenType                     & \textbf{\textcolor{red!80!black}{49.07}} & 47.47 &  45.05    & \underline{\textcolor{blue!80!black}{48.80}}  & 40.00  & 43.20 & 46.40 & 42.67 & 46.93 & 47.47  & 44.27  \\
    ShapeletSim                    & \textbf{\textcolor{red!80!black}{85.56}}  & 60.00 & 64.84 & \underline{\textcolor{blue!80!black}{82.78}}  & 50.00 &  52.78 & 58.33 & 47.22  & 58.33 & 54.44  &  47.78     \\
    ShapesAll                      & \textbf{\textcolor{red!80!black}{79.67}} & \underline{\textcolor{blue!80!black}{76.33}} &  53.54    & 74.67  & 61.00  & 67.83 & 61.00 & 67.33 & 70.83 & 70.00  & 75.00 \\
    SmallKitchenAppliances         & \textbf{\textcolor{red!80!black}{81.33}} & 73.07 &  66.20    & \underline{\textcolor{blue!80!black}{78.93}}  & 65.87  & 37.33 & 66.67 & 59.73 & 59.47 & 65.07  & 30.40 \\
    SonyAIBORobotSurface2          & \underline{\textcolor{blue!80!black}{92.55}}  & 83.00 & 85.26 & \textbf{\textcolor{red!80!black}{94.65}}  & 73.98  &  79.43 & 83.11 & 82.69  & 87.09 & 87.41  &  83.63     \\
    StarLightCurves                & 95.93 & \textbf{\textcolor{red!80!black}{97.09}} &  94.21    & \underline{\textcolor{blue!80!black}{96.27}}  & 94.01  & 85.66 & 89.40 & 87.82 & 91.20 & 93.73  & 94.01 \\
    Strawberry                     & 95.14 & \textbf{\textcolor{red!80!black}{96.76}} &  \underline{\textcolor{blue!80!black}{96.19}}    & 94.59  & 95.41  & 94.05 & 67.03 & 59.19 & 90.81 & 92.16  & 94.86 \\
    SwedishLeaf                    & \underline{\textcolor{blue!80!black}{93.92}}  & \textbf{\textcolor{red!80!black}{94.56}} & 88.42 & 93.76  & 86.72 &  86.08 & 86.24 & 73.44  & 83.36 & 83.52  &  87.20     \\
    SyntheticControl               & \underline{\textcolor{blue!80!black}{98.33}} & 98.00 &  93.58    & \textbf{\textcolor{red!80!black}{99.00}}  & 97.67  & 87.00 & 54.33 & 81.33 & 94.67 & 96.67  & 90.00 \\
    ToeSegmentation1               & \underline{\textcolor{blue!80!black}{89.04}} & \textbf{\textcolor{red!80!black}{92.98}} &  57.77    & 79.39  & 52.63  & 60.09 & 62.72 & 59.65 & 54.82 & 57.89  & 59.21 \\
    ToeSegmentation2               & \underline{\textcolor{blue!80!black}{87.69}} & 79.23 &  66.41    & \textbf{\textcolor{red!80!black}{88.46}}  & 83.85  & 69.23 & 55.38 & 54.62 & 66.92 & 52.31  & 53.85 \\
    Trace                          & \textbf{\textcolor{red!80!black}{100.00}} & 98.00 &  80.00    & \underline{\textcolor{blue!80!black}{100.00}} & 64.00  & 51.00 & 56.00 & 60.00 & 57.00 & 74.00  & 84.00  \\
    TwoLeadECG                     & \underline{\textcolor{blue!80!black}{94.29}}  & \textbf{\textcolor{red!80!black}{99.65}} & 76.79 & 92.71  & 81.21 & 61.98  & 64.35 & 60.84  & 63.56 & 61.46  &  85.60     \\
    TwoPatterns                    & \underline{\textcolor{blue!80!black}{99.98}} & 99.60  &  98.34    & \textbf{\textcolor{red!80!black}{100.00}} & 96.85  & 86.30 & 78.30 & 90.20 & 98.20 & 99.70  & 72.70 \\
    UWaveGestureLibraryX           & \textbf{\textcolor{red!80!black}{80.96}} & 78.53 &  76.22    & 78.73  & 75.01  & 73.39 & 70.18 & 72.92 & 76.13 & \underline{\textcolor{blue!80!black}{79.06}}  & 75.46 \\
    UWaveGestureLibraryY           & \textbf{\textcolor{red!80!black}{71.69}} & 69.82 &  66.95    & \underline{\textcolor{blue!80!black}{70.04}}  & 66.89  & 66.55 & 63.15 & 63.87 & 66.11 & 67.50  & 65.75 \\
    UWaveGestureLibraryZ           & \textbf{\textcolor{red!80!black}{74.57}} & \underline{\textcolor{blue!80!black}{72.05}} &  68.65    & 71.80  & 68.23  & 68.17 & 63.12 & 59.85 & 67.95 & 70.21  & 68.01 \\
    UWaveGestureLibraryAll         & \underline{\textcolor{blue!80!black}{95.51}} & 90.70 &  94.05    & \textbf{\textcolor{red!80!black}{96.29}}  & 93.50  & 93.08 & 92.83 & 91.35 & 92.74 & 90.76  & 83.86 \\
    Wafer                          & \textbf{\textcolor{red!80!black}{99.59}} & 99.43 &  99.17    & 99.25  & 98.51  & 99.38 & 89.33 & 99.38 & \underline{\textcolor{blue!80!black}{99.51}} & 99.45  & 98.72 \\
    Wine                           & 61.11  & \underline{\textcolor{blue!80!black}{77.78}} &  50.00    & 50.00  & 50.00  & 53.70 & 51.85 & 50.00 & 50.00 & 50.00  & \textbf{\textcolor{red!80!black}{90.74}} \\
    WordSynonyms                   & \underline{\textcolor{blue!80!black}{59.87}}  & \textbf{\textcolor{red!80!black}{61.13}} &  52.51    & 46.39  & 44.69  & 46.71 & 33.23 & 47.02 & 55.49 & 55.96  & 48.90 \\
    Worms                          & 54.55 & \textbf{\textcolor{red!80!black}{70.13}} &  53.25    & 42.86  & \underline{\textcolor{blue!80!black}{58.44}}  & 46.75 & 44.16 & 42.86 & 55.84 & 53.25  & 48.05 \\
    WormsTwoClass                  & \textbf{\textcolor{red!80!black}{74.03}} & \underline{\textcolor{blue!80!black}{74.03}} &  63.64    & 57.14  & 61.04  & 64.94 & 62.34 & 57.14 & 62.34 & 63.64  & 59.74 \\
    Yoga                           & 72.43  & \textbf{\textcolor{red!80!black}{86.13}} & 79.21 & 75.93  & 79.00 &  77.27 & \underline{\textcolor{blue!80!black}{79.50}} & 71.00  & 78.07 & 75.43  &  78.30     \\
    \cmidrule(lr){1-12}
    Avg                            & \textbf{\textcolor{red!80!black}{80.22}}  & \underline{\textcolor{blue!80!black}{78.46}} &  72.43    & 76.77  & 69.86  & 69.34 & 63.75 & 65.77  & 70.31 & 72.49  & 71.02 \\
    \cmidrule(lr){1-12}
    1st count                      & \textbf{\textcolor{red!80!black}{25}} & \underline{\textcolor{blue!80!black}{21}} & 5 & 12 & 2 & 3 & 2 & 0 & 3 & 1 & 4 \\
    \bottomrule
    \end{tabular}%
    }
\caption{Classification performance on the UCR datasets measured by accuracy (\%). The best results are in \textbf{\textcolor{red!80!black}{red}}, and the second-best results are \underline{\textcolor{blue!80!black}{blue}}.}
\label{tab:UCR_result}
\end{table*}

\begin{table*}[htbp]
\centering
    \resizebox{\textwidth}{!}{%
    \begin{tabular}{c|c|c|c|c|c|c|c|c|c|c|c}
    \toprule
    \makecell[c]{Models}
    & \multicolumn{1}{c|}{\makecell[c]{PRISM}}
    & \multicolumn{1}{c|}{\makecell[c]{APTF}}
    & \multicolumn{1}{c|}{\makecell[c]{CA-STGCL}}
    & \multicolumn{1}{c|}{\makecell[c]{TSLANet}}
    & \multicolumn{1}{c|}{\makecell[c]{FC-STGNN}}
    & \multicolumn{1}{c|}{\makecell[c]{iTransformer}}
    & \multicolumn{1}{c|}{\makecell[c]{TimesNet}}
    & \multicolumn{1}{c|}{\makecell[c]{GPT4TS}}
    & \multicolumn{1}{c|}{\makecell[c]{Crossformer}}
    & \multicolumn{1}{c|}{\makecell[c]{PatchTST}}
    & \multicolumn{1}{c}{\makecell[c]{TS2Vec}} \\
    \midrule
    ArticularyWordRecognition & \textbf{\textcolor{red!80!black}{99.00}}  & 96.33 &  94.29   & \underline{\textcolor{blue!80!black}{98.67}}  &  89.33 & 98.33 &  70.33   & 95.33    &  97.67  &  97.67    & 68.67    \\
    AtrialFibrillation        & 40.00 & 33.33 &  40.00   & 33.33  &  33.33 & 33.33 &  \underline{\textcolor{blue!80!black}{46.67}}   & 40.00    &  \textbf{\textcolor{red!80!black}{60.00}}  &  46.67    & 40.00    \\
    BasicMotions              & \textbf{\textcolor{red!80!black}{100.00}} & 77.50 &  \underline{\textcolor{blue!80!black}{100.00}}  & 100.00 &  80.00 & 47.50 &  60.00   & 92.50    &  60.00  &  62.50    & 92.50    \\
    Cricket                   & \underline{\textcolor{blue!80!black}{97.22}} & 87.50 &  88.89   & \textbf{\textcolor{red!80!black}{98.61}}  &  83.33 & 88.89 &  88.89   & 90.28    &  90.28  &  91.67    & 55.56    \\
    Epilepsy                  & \textbf{\textcolor{red!80!black}{98.55}} & 80.43 &  87.68   & \underline{\textcolor{blue!80!black}{97.83}}  &  86.23 & 46.38 &  19.57   & 71.01    &  61.59  &  92.75    & 71.74    \\
    EthanolConcentration      & 30.04  & 27.76 &  \textbf{\textcolor{red!80!black}{40.14}}   & 28.90  &  29.28 & 28.52 &  28.52   & \underline{\textcolor{blue!80!black}{34.98}}    &  26.62  &  27.76    & 28.52    \\
    FaceDetection             & 58.46  & 58.57 &  62.75   & 61.83  &  65.47 & 65.52 &  66.83   & 65.92    &  \underline{\textcolor{blue!80!black}{66.94}}  &  \textbf{\textcolor{red!80!black}{67.31}}    & 52.61    \\
    FingerMovements           & \underline{\textcolor{blue!80!black}{60.00}}  & 56.00 &  \textbf{\textcolor{red!80!black}{63.00}}   & 52.00  &  52.00 & 55.00 &  49.00   & 55.00    &  56.00  &  58.00    & 49.00    \\
    HandMovementDirection     & 43.24  & 37.84 & 37.84 & 44.59  & 40.54 & 47.30  & \underline{\textcolor{blue!80!black}{52.70}} & 50.00  & \textbf{\textcolor{red!80!black}{54.05}} & 50.00  &  33.78     \\
    Handwriting               & \underline{\textcolor{blue!80!black}{43.29}}  & 18.71 & 9.14  & \textbf{\textcolor{red!80!black}{53.06}}  & 14.24 & 17.53  & 26.71 & 24.35  & 23.06 & 24.35  &  16.35     \\
    Heartbeat                 & \textbf{\textcolor{red!80!black}{74.63}}  & 68.78 &  72.68   & \underline{\textcolor{blue!80!black}{73.66}}  &  72.68 & 72.20 &  72.68   & 72.20    &  72.20  &  70.24    & 72.20    \\
    Libras                    & \textbf{\textcolor{red!80!black}{92.78}}  & 75.00 &  65.53   & \underline{\textcolor{blue!80!black}{84.44}}  &  61.11 & 62.22 &  32.22   & 27.22    &  73.33  &  72.22    & 79.44    \\
    LSST                      & 52.76  & 45.99 &  \underline{\textcolor{blue!80!black}{62.20}}   & \textbf{\textcolor{red!80!black}{62.41}}  &  61.07 & 51.05 &  48.13   & 53.28    &  51.34  &  54.62    & 39.87    \\
    NATOPS                    & \textbf{\textcolor{red!80!black}{98.33}} & 88.33 &  84.89   & \underline{\textcolor{blue!80!black}{96.67}}  &  82.78 & 79.44 &  36.11   & 73.89    &  78.89  &  75.00    & 76.67    \\
    PEMS-SF                   & 72.83  & 76.88 & \underline{\textcolor{blue!80!black}{86.36}} & 72.25  & 79.77 & \textbf{\textcolor{red!80!black}{88.44}}  & 80.92 &  69.36 & 76.30 & 76.30  & 69.36      \\
    PenDigits                 & 88.31 & \underline{\textcolor{blue!80!black}{97.94}} &  96.29   & \textbf{\textcolor{red!80!black}{98.46}}  &  94.28  & 97.14 &  97.74   & 97.57    &  96.57  &  96.17    & 96.54    \\
    PhonemeSpectra            & \textbf{\textcolor{red!80!black}{25.50}} & 10.92  &  8.95    & \underline{\textcolor{blue!80!black}{17.75}}  &  5.70  & 9.72 &  13.12   & 10.14    &  13.15  &  12.05    & 9.13     \\
    RacketSports              & 80.26  & 73.68 & \underline{\textcolor{blue!80!black}{86.07}} & \textbf{\textcolor{red!80!black}{89.47}}  & 82.90 &  73.03 & 78.29 & 75.66  & 78.29 & 75.66  &  67.76     \\
    SelfRegulationSCP1        & 83.28  & 88.74 &  90.53   & 72.01  &  \textbf{\textcolor{red!80!black}{92.49}} & 85.32 &  82.59   & \underline{\textcolor{blue!80!black}{92.15}}    &  85.32  &  84.30    & 86.01    \\
    SelfRegulationSCP2        & \textbf{\textcolor{red!80!black}{62.78}}  & 52.22 &  56.76   & 49.44  &  \underline{\textcolor{blue!80!black}{57.22}} & 55.00 &  56.67   & 54.44    &  55.00  &  55.00    & 51.11    \\
    UWaveGestureLibrary       & \underline{\textcolor{blue!80!black}{88.44}}  & 82.50 &  73.18   & \textbf{\textcolor{red!80!black}{90.00}}  &  77.50 & 81.88 &  77.19   & 83.44    &  80.94  &  83.44    & 65.00    \\
    \cmidrule(lr){1-12}
    Avg                       & \textbf{\textcolor{red!80!black}{70.94}} & 63.57 &   67.01   & \underline{\textcolor{blue!80!black}{70.26}}  &  63.87 & 61.13  &  56.42   & 63.27    &  64.64  & 65.41     & 58.18     \\
    \cmidrule(lr){1-12}
    1st count                 & \textbf{\textcolor{red!80!black}{8}} & 0 & 2 & \underline{\textcolor{blue!80!black}{6}} & 1 & 1 & 0 & 0 & 2 & 1 & 0 \\
    \bottomrule
    \end{tabular}%
    }
\caption{Classification performance on the UEA datasets measured by accuracy (\%). The best results are in \textbf{\textcolor{red!80!black}{red}}, and the second-best results are \underline{\textcolor{blue!80!black}{blue}}.}
\label{tab:UEA_result}
\end{table*}



\begin{table*}[htbp]
\centering
\resizebox{\textwidth}{!}{%
\begin{tabular}{c|c|cc|cc|cc|cc|cc|cc|cc|cc|cc|cc}
\toprule
\multicolumn{2}{c}{Methods}
& \multicolumn{2}{c}{PRISM}
& \multicolumn{2}{c}{TimeFilter}
& \multicolumn{2}{c}{CA-STGCL}
& \multicolumn{2}{c}{TSLANet}
& \multicolumn{2}{c}{FC-STGNN}
& \multicolumn{2}{c}{iTransformer}
& \multicolumn{2}{c}{TimesNet}
& \multicolumn{2}{c}{GPT4TS}
& \multicolumn{2}{c}{Crossformer}
& \multicolumn{2}{c}{PatchTST} \\
\midrule
\multicolumn{2}{c|}{Metric}
& MSE $\downarrow$ & MAE $\downarrow$
& MSE $\downarrow$ & MAE $\downarrow$
& MSE $\downarrow$ & MAE $\downarrow$
& MSE $\downarrow$ & MAE $\downarrow$
& MSE $\downarrow$ & MAE $\downarrow$
& MSE $\downarrow$ & MAE $\downarrow$
& MSE $\downarrow$ & MAE $\downarrow$
& MSE $\downarrow$ & MAE $\downarrow$
& MSE $\downarrow$ & MAE $\downarrow$
& MSE $\downarrow$ & MAE $\downarrow$   \\
\midrule
\multirow{5}{*}{\rotatebox{90}{ECL}}
& 96
& \underline{\textcolor{blue!80!black}{0.133}} & \underline{\textcolor{blue!80!black}{0.228}}
& 0.139 & 0.237
& 0.201 & 0.311
& \textbf{\textcolor{red!80!black}{0.132}} & \textbf{\textcolor{red!80!black}{0.227}}
& 0.202 & 0.311
& 0.148 & 0.240
& 0.165 & 0.270
& 0.139 & 0.237
& 0.150 & 0.252
& 0.180 & 0.272  \\
& 192
& \underline{\textcolor{blue!80!black}{0.149}} & \underline{\textcolor{blue!80!black}{0.244}}
& 0.164 & 0.260
& 0.218 & 0.327
& \textbf{\textcolor{red!80!black}{0.147}} & \textbf{\textcolor{red!80!black}{0.241}}
& 0.242 & 0.341
& 0.165 & 0.256
& 0.183 & 0.288
& 0.154 & 0.253
& 0.165 & 0.265
& 0.183 & 0.279   \\
& 336
& \underline{\textcolor{blue!80!black}{0.164}} & \underline{\textcolor{blue!80!black}{0.260}}
& 0.167 & 0.265
& 0.230 & 0.333
& \textbf{\textcolor{red!80!black}{0.162}} & \textbf{\textcolor{red!80!black}{0.257}}
& 0.255 & 0.353
& 0.178 & 0.271
& 0.197 & 0.300
& 0.168 & 0.266
& 0.193 & 0.294
& 0.204 & 0.295   \\
& 720
& \underline{\textcolor{blue!80!black}{0.202}} & \textbf{\textcolor{red!80!black}{0.290}}
& \textbf{\textcolor{red!80!black}{0.197}} & 0.293
& 0.267 & 0.366
& 0.203 & \underline{\textcolor{blue!80!black}{0.290}}
& 0.282 & 0.373
& 0.228 & 0.312
& 0.219 & 0.319
& 0.207 & 0.296
& 0.228 & 0.320
& 0.245 & 0.328   \\
\cmidrule(lr){2-22}
& Avg
& \underline{\textcolor{blue!80!black}{0.162}} & \underline{\textcolor{blue!80!black}{0.256}}
& 0.167 & 0.264
& 0.229 & 0.334
& \textbf{\textcolor{red!80!black}{0.161}} & \textbf{\textcolor{red!80!black}{0.254}}
& 0.245 & 0.345
& 0.179 & 0.270
& 0.191 & 0.294
& 0.167 & 0.263
& 0.184 & 0.283
& 0.203 & 0.294   \\
\midrule
\multirow{5}{*}{\rotatebox{90}{ETTh1}}
& 96
& \textbf{\textcolor{red!80!black}{0.370}} & 0.404
& 0.392 & 0.403
& 0.557 & 0.532
& \underline{\textcolor{blue!80!black}{0.374}} & \underline{\textcolor{blue!80!black}{0.402}}
& 0.551 & 0.545
& 0.423 & 0.430
& 0.389 & 0.412
& 0.385 & 0.403
& 0.406 & 0.436
& 0.378 & \textbf{\textcolor{red!80!black}{0.399}}   \\
& 192
& \textbf{\textcolor{red!80!black}{0.406}} & 0.425
& 0.422 & \textbf{\textcolor{red!80!black}{0.421}}
& 0.754 & 0.622
& \underline{\textcolor{blue!80!black}{0.416}} & 0.432
& 0.811 & 0.663
& 0.477 & 0.460
& 0.438 & 0.440
& 0.429 & \underline{\textcolor{blue!80!black}{0.421}}
& 0.462 & 0.465
& 0.425 & 0.431   \\
& 336
& \textbf{\textcolor{red!80!black}{0.390}} & \textbf{\textcolor{red!80!black}{0.417}}
& 0.491 & 0.454
& 0.744 & 0.622
& \underline{\textcolor{blue!80!black}{0.404}} & \underline{\textcolor{blue!80!black}{0.432}}
& 0.740 & 0.641
& 0.527 & 0.487
& 0.493 & 0.470
& 0.440 & 0.433
& 0.606 & 0.571
& 0.470 & 0.458  \\
& 720
& \textbf{\textcolor{red!80!black}{0.467}} & \underline{\textcolor{blue!80!black}{0.472}}
& 0.489 & 0.472
& 0.946 & 0.766
& 0.495 & 0.495
& 0.900 & 0.731
& 0.545 & 0.517
& 0.519 & 0.494
& \underline{\textcolor{blue!80!black}{0.468}} & \textbf{\textcolor{red!80!black}{0.471}}
& 0.802 & 0.696
& 0.516 & 0.503  \\
\cmidrule(lr){2-22}
& Avg
& \textbf{\textcolor{red!80!black}{0.408}} & \textbf{\textcolor{red!80!black}{0.430}}
& 0.449 & 0.438
& 0.750 & 0.636
& \underline{\textcolor{blue!80!black}{0.422}} & 0.440
& 0.751 & 0.645
& 0.493 & 0.474
& 0.460 & 0.454
& 0.431 & \underline{\textcolor{blue!80!black}{0.432}}
& 0.569 & 0.542
& 0.447 & 0.448  \\
\midrule
\multirow{5}{*}{\rotatebox{90}{ETTh2}}
& 96
& \textbf{\textcolor{red!80!black}{0.259}} & \textbf{\textcolor{red!80!black}{0.329}}
& 0.291 & 0.341
& 0.500 & 0.496
& \underline{\textcolor{blue!80!black}{0.274}} & \underline{\textcolor{blue!80!black}{0.340}}
& 0.461 & 0.463
& 0.302 & 0.352
& 0.338 & 0.372
& 0.295 & 0.354
& 0.803 & 0.621
& 0.291 & 0.346  \\
& 192
& \textbf{\textcolor{red!80!black}{0.310}} & \textbf{\textcolor{red!80!black}{0.365}}
& 0.368 & 0.390
& 0.464 & 0.490
& \underline{\textcolor{blue!80!black}{0.325}} & \underline{\textcolor{blue!80!black}{0.377}}
& 0.471 & 0.494
& 0.389 & 0.404
& 0.404 & 0.414
& 0.350 & 0.387
& 3.108 & 1.399
& 0.385 & 0.409  \\
& 336
& \textbf{\textcolor{red!80!black}{0.306}} & \textbf{\textcolor{red!80!black}{0.369}}
& 0.419 & 0.432
& 0.949 & 0.699
& \underline{\textcolor{blue!80!black}{0.317}} & \underline{\textcolor{blue!80!black}{0.378}}
& 0.635 & 0.593
& 0.430 & 0.438
& 0.455 & 0.456
& 0.382 & 0.405
& 2.876 & 1.462
& 0.412 & 0.429  \\
& 720
& \textbf{\textcolor{red!80!black}{0.376}} & \textbf{\textcolor{red!80!black}{0.423}}
& 0.462 & 0.464
& 1.117 & 0.811
& \underline{\textcolor{blue!80!black}{0.402}} & \underline{\textcolor{blue!80!black}{0.441}}
& 0.820 & 0.711
& 0.434 & 0.451
& 0.434 & 0.446
& 0.413 & 0.449
& 2.710 & 1.368
& 0.433 & 0.453  \\
\cmidrule(lr){2-22}
& Avg
& \textbf{\textcolor{red!80!black}{0.313}} & \textbf{\textcolor{red!80!black}{0.372}}
& 0.385 & 0.407
& 0.758 & 0.624
& \underline{\textcolor{blue!80!black}{0.330}} & \underline{\textcolor{blue!80!black}{0.384}}
& 0.597 & 0.565
& 0.389 & 0.411
& 0.408 & 0.422
& 0.360 & 0.399
& 2.375 & 1.213
& 0.380 & 0.409  \\
\midrule
\multirow{5}{*}{\rotatebox{90}{ETTm1}}
& 96
& \textbf{\textcolor{red!80!black}{0.293}} & \underline{\textcolor{blue!80!black}{0.350}}
& 0.319 & 0.358
& 0.364 & 0.410
& \underline{\textcolor{blue!80!black}{0.296}} & 0.353
& 0.450 & 0.460
& 0.346 & 0.378
& 0.333 & 0.375
& 0.297 & \textbf{\textcolor{red!80!black}{0.349}}
& 0.362 & 0.407
& 0.322 & 0.364  \\
& 192
& \textbf{\textcolor{red!80!black}{0.330}} & \textbf{\textcolor{red!80!black}{0.372}}
& 0.364 & 0.382
& 0.448 & 0.462
& 0.337 & 0.379
& 0.529 & 0.516
& 0.385 & 0.395
& 0.407 & 0.413
& \underline{\textcolor{blue!80!black}{0.334}} & \underline{\textcolor{blue!80!black}{0.372}}
& 0.381 & 0.421
& 0.377 & 0.395  \\
& 336
& \textbf{\textcolor{red!80!black}{0.356}} & \textbf{\textcolor{red!80!black}{0.392}}
& 0.392 & 0.403
& 0.449 & 0.473
& \underline{\textcolor{blue!80!black}{0.366}} & 0.396
& 0.550 & 0.516
& 0.424 & 0.420
& 0.414 & 0.421
& 0.368 & \underline{\textcolor{blue!80!black}{0.394}}
& 0.647 & 0.580
& 0.399 & 0.407  \\
& 720
& \textbf{\textcolor{red!80!black}{0.416}} & \underline{\textcolor{blue!80!black}{0.423}}
& 0.459 & 0.437
& 0.557 & 0.535
& 0.439 & 0.435
& 0.572 & 0.546
& 0.490 & 0.456
& 0.484 & 0.460
& \underline{\textcolor{blue!80!black}{0.418}} & \textbf{\textcolor{red!80!black}{0.422}}
& 0.794 & 0.694
& 0.458 & 0.445  \\
\cmidrule(lr){2-22}
& Avg
& \textbf{\textcolor{red!80!black}{0.349}} & \textbf{\textcolor{red!80!black}{0.384}}
& 0.384 & 0.395
& 0.455 & 0.470
& 0.360 & 0.391
& 0.525 & 0.510
& 0.411 & 0.412
& 0.410 & 0.417
& \underline{\textcolor{blue!80!black}{0.354}} & \underline{\textcolor{blue!80!black}{0.384}}
& 0.546 & 0.526
& 0.389 & 0.403  \\
\midrule
\multirow{5}{*}{\rotatebox{90}{ETTm2}}
& 96
& \textbf{\textcolor{red!80!black}{0.168}} & \underline{\textcolor{blue!80!black}{0.263}}
& 0.172 & \textbf{\textcolor{red!80!black}{0.258}}
& 0.241 & 0.335
& \underline{\textcolor{blue!80!black}{0.169}} & 0.263
& 0.262 & 0.353
& 0.185 & 0.271
& 0.188 & 0.270
& 0.170 & 0.264
& 0.287 & 0.372
& 0.188 & 0.270  \\
& 192
& \textbf{\textcolor{red!80!black}{0.226}} & \underline{\textcolor{blue!80!black}{0.302}}
& 0.236 & \textbf{\textcolor{red!80!black}{0.300}}
& 0.308 & 0.378
& 0.230 & 0.306
& 0.302 & 0.381
& 0.253 & 0.313
& 0.253 & 0.313
& \underline{\textcolor{blue!80!black}{0.226}} & 0.302
& 0.859 & 0.686
& 0.247 & 0.305  \\
& 336
& \textbf{\textcolor{red!80!black}{0.281}} & 0.340
& 0.294 & \textbf{\textcolor{red!80!black}{0.337}}
& 0.426 & 0.446
& \underline{\textcolor{blue!80!black}{0.287}} & \underline{\textcolor{blue!80!black}{0.339}}
& 0.394 & 0.425
& 0.315 & 0.351
& 0.326 & 0.353
& 0.290 & 0.344
& 1.211 & 0.797
& 0.308 & 0.347  \\
& 720
& \underline{\textcolor{blue!80!black}{0.359}} & \textbf{\textcolor{red!80!black}{0.384}}
& 0.401 & 0.399
& 0.511 & 0.494
& \textbf{\textcolor{red!80!black}{0.357}} & \underline{\textcolor{blue!80!black}{0.385}}
& 0.469 & 0.468
& 0.416 & 0.407
& 0.411 & 0.406
& 0.374 & 0.395
& 2.130 & 1.899
& 0.416 & 0.412  \\
\cmidrule(lr){2-22}
& Avg
& \textbf{\textcolor{red!80!black}{0.259}} & \textbf{\textcolor{red!80!black}{0.322}}
& 0.276 & 0.324
& 0.371 & 0.413
& \underline{\textcolor{blue!80!black}{0.261}} & \underline{\textcolor{blue!80!black}{0.323}}
& 0.357 & 0.407
& 0.292 & 0.336
& 0.295 & 0.336
& 0.265 & 0.326
& 1.122 & 0.939
& 0.290 & 0.333  \\
\midrule
\multirow{5}{*}{\rotatebox{90}{Exchange}}
& 96
& \textbf{\textcolor{red!80!black}{0.081}} & \textbf{\textcolor{red!80!black}{0.197}}
& 0.101 & 0.221
& 0.512 & 0.568
& \underline{\textcolor{blue!80!black}{0.081}} & \underline{\textcolor{blue!80!black}{0.199}}
& 0.958 & 0.701
& 0.094 & 0.216
& 0.108 & 0.232
& 0.083 & 0.200
& 0.255 & 0.365
& 0.094 & 0.211  \\
& 192
& \textbf{\textcolor{red!80!black}{0.168}} & \textbf{\textcolor{red!80!black}{0.290}}
& 0.195 & 0.315
& 0.967 & 0.787
& \underline{\textcolor{blue!80!black}{0.172}} & 0.295
& 0.845 & 0.752
& 0.187 & 0.309
& 0.220 & 0.341
& 0.172 & \underline{\textcolor{blue!80!black}{0.294}}
& 0.465 & 0.504
& 0.183 & 0.299  \\
& 336
& \textbf{\textcolor{red!80!black}{0.319}} & \textbf{\textcolor{red!80!black}{0.406}}
& 0.373 & 0.440
& 1.837 & 1.084
& \underline{\textcolor{blue!80!black}{0.323}} & \underline{\textcolor{blue!80!black}{0.410}}
& 3.192 & 1.476
& 0.337 & 0.422
& 0.364 & 0.445
& 0.349 & 0.426
& 1.246 & 0.874
& 0.352 & 0.432  \\
& 720
& \underline{\textcolor{blue!80!black}{0.872}} & 0.723
& 0.902 & 0.715
& 2.892 & 1.402
& 0.879 & 0.730
& 3.564 & 1.581
& 0.875 & \underline{\textcolor{blue!80!black}{0.707}}
& 0.958 & 0.742
& \textbf{\textcolor{red!80!black}{0.870}} & \textbf{\textcolor{red!80!black}{0.706}}
& 1.757 & 1.064
& 0.951 & 0.732  \\
\cmidrule(lr){2-22}
& Avg
& \textbf{\textcolor{red!80!black}{0.360}} & \textbf{\textcolor{red!80!black}{0.404}}
& 0.393 & 0.423
& 1.552 & 0.960
& \underline{\textcolor{blue!80!black}{0.364}} & 0.409
& 2.140 & 1.128
& 0.373 & 0.414
& 0.413 & 0.440
& 0.369 & \underline{\textcolor{blue!80!black}{0.407}}
& 0.931 & 0.702
& 0.395 & 0.419  \\

\bottomrule
\end{tabular}
}
\caption{Full forecasting results on all benchmark datasets across different prediction lengths $\in \{96, 192, 336, 720\}$. Lower MSE and MAE values indicate better performance. The best results are in \textbf{\textcolor{red!80!black}{red}}, and the second-best results are \underline{\textcolor{blue!80!black}{blue}}.}
\label{tab:fore_full_result}
\end{table*}

\end{document}